\documentclass[10pt,journal,letterpaper]{IEEEtran}
\usepackage[T1]{fontenc}
\usepackage[utf8]{inputenc}
\usepackage[english]{babel}
\usepackage{amsmath,amssymb,bm}
\usepackage{graphicx,booktabs,array,tabularx,multirow,adjustbox}
\usepackage{cite,placeins,dblfloatfix}
\usepackage{balance}
\usepackage[hidelinks]{hyperref}
\hypersetup{pdfauthor={},pdfcreator={LaTeX with IEEEtran}}
\newcommand{\CE}{\operatorname{CE}}
\newcommand{\sg}{\operatorname{sg}}
\newcommand{\TopK}{\operatorname{TopK}}
\newcommand{\GELU}{\operatorname{GELU}}
\newcommand{\Repl}{\operatorname{Repl}}
\newcommand{\Core}{\operatorname{Core}}
\newcommand{\CDA}{\operatorname{CDA}}

\hypersetup{pdftitle={Perturbation-Prior Routing Regularization for Sparse Visual Expert Adapters},pdfsubject={Preprint; main paper and supplementary material},pdfauthor={Yufei Gao, Jiaqi Li, Yameng Zhang, Yanjie Zhou, Qing Li, Yucheng Shi, Ziyu Li, Lei Shi, Jie Li, Xia Wu}}
\title{Perturbation-Prior Routing Regularization\\
for Sparse Visual Expert Adapters}
\author{%
Yufei~Gao,~\IEEEmembership{Member,~IEEE},
Jiaqi~Li, Yameng~Zhang, Yanjie~Zhou, Qing~Li,\\
Yucheng~Shi, Ziyu~Li, Lei~Shi,
Jie~Li,~\IEEEmembership{Fellow,~IEEE},
and Xia~Wu,~\IEEEmembership{Senior~Member,~IEEE}%
\thanks{This work was supported in part by the National Science Fund for Distinguished Young Scholars of China under Grant 62325601, in part by the National Natural Science Foundation of China under Grants T2600387, 92470125, 62506037, and 82402395, in part by the Natural Science Foundation of Henan Province under Grant 262300421812, in part by the Fundamental Research Funds for the Central Universities under Grant \mbox{XSQD-6120240006}, and in part by the Henan Province Medical Science and Technology Research Co-Development Program under Grant LHGJ20250037. \textit{(Corresponding author: Xia Wu.)}}%
\thanks{Yufei Gao, Jiaqi Li, Lei Shi, and Jie Li are with the School of Cyber Science and Engineering, Zhengzhou University, Zhengzhou 450001, China (e-mail: \mbox{yfgao@zzu.edu.cn}; \mbox{jqli0426@gs.zzu.edu.cn}; \mbox{shilei@zzu.edu.cn}; \mbox{lijiecs@sjtu.edu.cn}).}%
\thanks{Yameng Zhang is with the Department of Pathology, Henan Provincial People's Hospital; People's Hospital of Zhengzhou University, Zhengzhou 450003, China (e-mail: \mbox{yamengzhang@zzu.edu.cn}).}%
\thanks{Yanjie Zhou is with the School of Management, Zhengzhou University, Zhengzhou 450001, China (e-mail: \mbox{ieyjzhou@zzu.edu.cn}).}%
\thanks{Qing Li, Ziyu Li, and Xia Wu are with the School of Computer Science and Technology, Beijing Institute of Technology, Beijing 100081, China (e-mail: \mbox{liqing@bit.edu.cn}; \mbox{ziyuli@bit.edu.cn}; \mbox{wuxia@bit.edu.cn}).}%
\thanks{Yucheng Shi is with the School of Computer and Artificial Intelligence, Zhengzhou University, Zhengzhou 450001, China (e-mail: \mbox{ieycshi@zzu.edu.cn}).}%
}
\begin{document}
\maketitle

\begin{abstract}
Sparse visual expert adapters can assign label-preserving views to different experts, yet prediction consistency alone does not specify how much clean-view computation should be retained. We introduce Ordered Conditional Expert Set Evolution (Ordered CESE), a layerwise routing regularizer conditioned on perturbation category. At each adapted block, the clean view supplies reference expert identities that are detached in the routing losses. The objective anchors appearance views to the highest-ranked clean expert, imposes a lower bound on clean-set probability mass for degradation and an upper bound for occlusion, and softly orders reference mass across these categories. The constraints act on full router probabilities before hard top-$k$ selection and are combined with balancing computed separately within each layer. They apply only during training; inference uses one image with the same architecture and active expert budget. In the primary five-seed CIFAR-100 comparison with ViT-B/16, Ordered CESE improves clean accuracy by 0.50 percentage points and mean accuracy over 95 CIFAR-100-C conditions by 0.96 points over matched multiview training. Routing analysis records changes in both reference mass and selected expert identities. Gains depend on expert budget and protocol; follow-up tests establish neither a uniquely preferred fixed order nor stable Tiny-ImageNet or held-out gains.
\end{abstract}


\section{Introduction}
Visual perturbations can reduce recognition accuracy while preserving object labels. Corruption benchmarks and natural shifts expose this sensitivity~\cite{r1,r19,r31,r32,r35}, motivating augmentation, adaptation, and domain generalization~\cite{r39}. Existing approaches regulate inputs or predictions~\cite{r2,r36,r37,r38}, representation bias, or model statistics~\cite{r33,r34}. Sparse mixture of experts (MoE) adds a computation decision: similar predictions may use different experts.

Expert changes can reflect nuisance sensitivity or useful adaptation. Appearance changes may replace useful expert computation while relevant cues remain available; occlusion may remove those cues and favor other experts. Identical routing across all views can restrict adaptation, whereas unconstrained routing does not control clean-expert retention. We therefore study a category-conditioned prior that favors more retention for appearance changes and permits more replacement under occlusion. This is a soft training hypothesis; it does not require every image to obey an order or equate routing separation with robustness.

Sparse routing separates model capacity from active computation~\cite{r3}, and allocation and utilization mechanisms extend to vision and multimodal models~\cite{r4,r6,r22,r23,r24,r25,r26,r27,r28}. Related methods constrain cross-view router correlations~\cite{r8}, distill teacher routing~\cite{r9}, or modify representation updates~\cite{r10}. Ordered CESE specifies how the routing response should depend on the perturbation category. At each adapted layer of a frozen vision transformer~\cite{r5,r11,r12,r13,r30}, it uses the clean view to identify reference experts and regularizes the perturbed view's probability on those identities. Appearance views retain affinity to the highest-ranked clean expert; degradation views receive a lower bound on clean top-$k$ set mass; occlusion views receive an upper bound that permits replacement. Soft ordering couples the category responses. Each constraint is evaluated within its own layer before losses are averaged, so satisfaction in another layer cannot cancel a local violation before penalization. The full router distribution receives supervision while hard top-$k$ execution is preserved.

The main empirical question is whether these constraints improve recognition beyond multiview training with the same sparse adapters. In the primary CIFAR-100 experiment with ViT-B/16 and eight experts of which two are active, the full objective improves clean accuracy by 0.50 percentage points and mean CIFAR-100-C accuracy by 0.96 points. Increased appearance reference mass and hard expert overlap accompany these gains. Expert-budget and follow-up order tests delimit this result. Initialization, checkpoint selection, and the paired evaluation protocol are specified in Section~\ref{sec:setup}.

Our contributions are:
\begin{itemize}
\item \textbf{A category-conditioned routing constraint for sparse visual adapters.} Ordered CESE combines a clean top-1 anchor with asymmetric bounds and soft ordering on clean top-$k$ reference mass. This design permits perturbation-dependent expert replacement while retaining selected clean computation, and applies its constraints separately at each layer without changing inference.
\item \textbf{Evidence for the benefits and limits of the constraint.} The primary CIFAR-100 comparison shows improved clean and corruption accuracy at a fixed sparse budget, together with changes in probability allocation and discrete expert retention. Component and budget studies show that the benefit depends on the objective and configuration, while follow-up order and held-out tests limit the generality of the prior. Routing separation is interpreted alongside recognition accuracy rather than used as a robustness measure.
\end{itemize}

\section{Related Work}
\subsection{Sparse Mixture of Experts and Router Learning}
Learned selection and balancing~\cite{r3} scale MoE capacity~\cite{r6,r22,r26}. Alternatives include balanced assignment, hashing, and expert choice~\cite{r23,r24,r25}. Vision extensions~\cite{r4,r28}, initialization from dense checkpoints~\cite{r27,r29}, and differentiable dispatch~\cite{r7} broaden these architectures; our adapters retain hard selection. Gating Dropout bypasses learned gates for experts on the same device~\cite{r49}. Hu et al. decorrelate activations within layers and couple routing probabilities across adjacent layers~\cite{r50}. PRC constrains cross-view router correlations~\cite{r8}; MomentumSMoE modifies representation updates~\cite{r10}; TGR-MoE distills routing from a frozen dense teacher~\cite{r9}. Ordered CESE uses category-specific clean references without another teacher.

\subsection{Efficient Visual Adaptation}
Adapters~\cite{r11}, low-rank updates~\cite{r12}, prompts~\cite{r13}, adaptation branches~\cite{r5}, and feature scales and shifts~\cite{r30} enable efficient adaptation. Yu et al. use sparse LoRA in frozen CLIP for continual learning, with class token routers for each task, incremental expert activation and freezing, and a distribution selector~\cite{r46}. Ordered CESE supervises paired-view reference retention. Matched sparse adapters isolate the added objective; dense adapters and LoRA provide capacity and accuracy context under the separate protocols reported in the supplement.

\subsection{Robust Recognition under Corruption and Distribution Shift}
Corruption benchmarks~\cite{r1} and natural shifts~\cite{r31,r32,r35} expose recognition sensitivity. ImageNet-R, ImageNet-Sketch, and ObjectNet test transfer~\cite{r19,r20,r21}; shape and texture cues also affect robustness~\cite{r33}. Augmentation and prediction consistency~\cite{r2,r36,r37,r38} depend on test corruptions~\cite{r14}. Other approaches adapt statistics~\cite{r34} or learn transferable representations~\cite{r39} through coupled networks, discriminative features, projections, and semantic messages~\cite{r40,r41,r44,r45}, and Web or exemplar multiview learning~\cite{r42,r43}. RSPC aligns features after adversarial patch corruption~\cite{r47}; CFA aligns unlabeled target features with stored source statistics during testing~\cite{r48}. Both evaluate CIFAR-100-C and ImageNet-C. CFA optimizes without paired clean inputs; Ordered CESE fixes inference parameters and uses clean references for training and offline analysis.

\subsection{View Consistency and Conditional Routing}
AugMix regularizes predictions~\cite{r2}; PRC constrains router relations~\cite{r8}. RoMA aligns routes of successful language neighbors in a pretrained task embedding space while freezing experts~\cite{r51}. Ordered CESE uses paired image views and constrains their probability on layer-specific clean expert identities, with different retention rules for appearance, degradation, and occlusion (Table~\ref{tab:origI}). Its distinguishing design is this conditional constraint, rather than the use of multiple views or measurement of routing agreement.

  \begin{table*}[!tp]\centering
  \caption{Reference signals and routing operations of methods related to Ordered CESE.}\label{tab:origI}
  \begingroup\footnotesize\setlength{\tabcolsep}{4pt}\renewcommand{\arraystretch}{1.12}%
  \begin{adjustbox}{max width=\textwidth}\begin{tabularx}{\linewidth}{@{}p{0.20\linewidth}p{0.33\linewidth}X@{}}
\toprule
Method & Reference signal or information & Operation \\
\midrule
AugMix [2] & Clean and stochastically augmented views of the same image & Regularizes consistency among predicted class distributions during training. \\
TGR-MoE [9] & Routing distributions produced from a frozen dense teacher's intermediate features & Distills teacher routing distributions into the student router through layerwise divergence losses during training. \\
Gating Dropout [49] & Stochastic gate bypass and placement of experts on the same device & Changes dispatch during training to reduce communication and regularize coadaptation between experts and routers. \\
Regularization within and across layers [50] & Expert activations within layers and routing probabilities across adjacent layers & Penalizes activation similarity and promotes expert pathways with high joint routing probability across layers. \\
RoMA [51] & Routes of successful neighbors in a pretrained task embedding space & Updates routers by aligning routes across samples, weighted by their similarity, while keeping experts frozen. \\
MomentumSMoE [10] & Expert outputs and a momentum state propagated across layers & Modifies representation updates through momentum in the forward computation. \\
PRC [8] & Clean and perturbed router probability matrices & Regularizes clean and perturbed router correlations toward an identity structure; our experiments port this regularizer to matched adapters with routing per image. \\
Ordered CESE & Layer-specific clean top-$k$ expert identities, the highest-ranked clean expert, and perturbation categories from paired training views & Applies an appearance anchor, asymmetric degradation/occlusion bounds, and soft category ordering to full router probabilities separately at each layer during training; hard top-$k$ inference is unchanged. \\
\bottomrule
\end{tabularx}
\end{adjustbox}%
  \endgroup\end{table*}

\section{Proposed Method}
Ordered CESE regularizes how a sparse visual adapter retains the clean view's expert computation under different perturbations. Its defining constraint is local to each adapted layer: appearance views are anchored to the strongest clean expert, degradation views retain a minimum probability mass on the clean expert set, and occlusion views may reduce that mass below an upper bound. Soft margins favor the category order appearance, degradation, then occlusion. The constraints are differentiable functions of full router probabilities, whereas the adapter executes only its hard top-$k$ experts. All conditional penalties and balancing are computed within layers before averaging. The primary evaluation uses this formulation, denoted A in the supplementary comparisons. The separate exploratory configuration B and its historical results are confined to Supplementary Section~\ref{sec:alternativeB}; they do not isolate cross-layer aggregation.

\begin{figure*}[!tp]
\centering\includegraphics[width=0.93\textwidth]{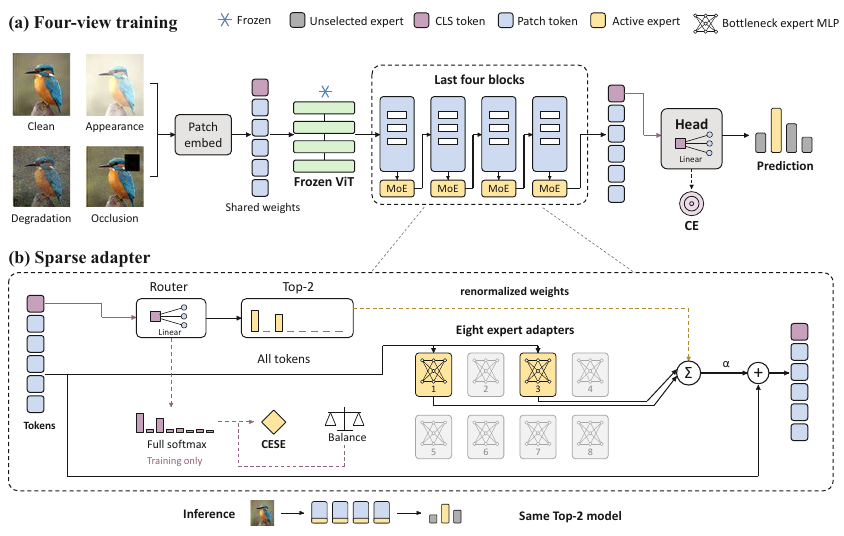}
\caption{Ordered CESE architecture and training. (a) Four views share a frozen ViT with sparse adapters after its last four blocks. (b) A router using the class token selects two of eight experts for all tokens and normalizes their weights for residual aggregation. Full probabilities support routing regularization and balancing; routers, adapters, and the classification head are trainable. Inference uses one image without a clean reference or perturbation label. Expert identities and probability bars are schematic.}
\label{fig:architecture}
\end{figure*}

\subsection{Sparse MoE Adapters}
We freeze a pretrained vision transformer and train its adapters, routers, and classification head. Let $L$ and $E$ denote adapted blocks and experts per adapter. For image $x$, $H_\ell(x)$ is the token sequence and $h_\ell(x)$ its class token. Router logits and selected experts are
\begin{equation}\label{eq:router}
\begin{aligned}
r_\ell(x)&=W_\ell h_\ell(x)+b_\ell,\\
\mathcal E_\ell^k(x)&=\TopK(r_\ell(x),k).
\end{aligned}
\end{equation}
Here, $\TopK(r_\ell(x),k)$ returns the indices of the $k$ largest logits. The full router probability and the weight of a selected expert are
\begin{equation}\label{eq:prob}
\begin{aligned}
q_{\ell,e}(x)&=\frac{\exp(r_{\ell,e}(x))}{\sum_{j=1}^E\exp(r_{\ell,j}(x))},\\
\widetilde q_{\ell,e}(x)&=\frac{\exp(r_{\ell,e}(x))}{\sum_{j\in\mathcal E_\ell^k(x)}\exp(r_{\ell,j}(x))}.
\end{aligned}
\end{equation}
Routing losses use $q$, normalized over all experts; adapter aggregation uses $\widetilde q$, normalized over the selected set. Each expert is a bottleneck multilayer perceptron applied independently to every token:
\begin{equation}\label{eq:expert}
f_{\ell,e}(u)=U_{\ell,e}\GELU(D_{\ell,e}u+a_{\ell,e})+c_{\ell,e}.
\end{equation}
Let $F_{\ell,e}(H)$ denote this operation on a token sequence. The adapter output is
\begin{equation}\label{eq:adapter}
H_\ell'=H_\ell+\alpha\sum_{e\in\mathcal E_\ell^k(x)}\widetilde q_{\ell,e}(x)F_{\ell,e}(H_\ell).
\end{equation}
The residual scale is $\alpha$, and all image tokens share the selected experts (Fig.~\ref{fig:architecture}). Gradients pass through frozen blocks to earlier trainable modules. Architecture and initialization settings are given in Section~\ref{sec:setup}.

\subsection{Paired Views and Clean References}
Each of $B$ labeled source images $(x_i,y_i)$ supplies four views, $\mathcal V=\{c,s,d,o\}$: clean, appearance (brightness or contrast), degradation (noise or blur), and occlusion. All views retain the source label; their categories define the routing prior. Supplementary Fig.~\ref{fig:original2} illustrates the categories with real CIFAR-100 images and pixel-change maps under separate diagnostic settings.

The clean view supplies a reference expert set at every adapted layer:
\begin{equation}\label{eq:reference}
C_{\ell i}=\sg\bigl(\mathcal E_\ell^k(x_i^c)\bigr).
\end{equation}
The stop-gradient operation fixes the reference indices for routing losses; the clean view still contributes to classification and balancing. Let $a_{\ell i}$ be the highest-scoring clean expert and $q_{\ell i,e}^v=q_{\ell,e}(x_i^v)$. The reference mass is
\begin{equation}\label{eq:mass}
m_{\ell i}^v=\sum_{e\in C_{\ell i}}q_{\ell i,e}^v.
\end{equation}
This statistic uses the full softmax before hard selection. It measures allocation to the reference expert identities and can change while the selected set remains fixed. Even the clean view's own mass can be below one, because its full router distribution assigns probability to unselected experts. Expert identities are local to each layer; no correspondence between equally numbered experts in different layers is assumed.

\begin{figure*}[!tp]
\centering\includegraphics[width=0.97\textwidth]{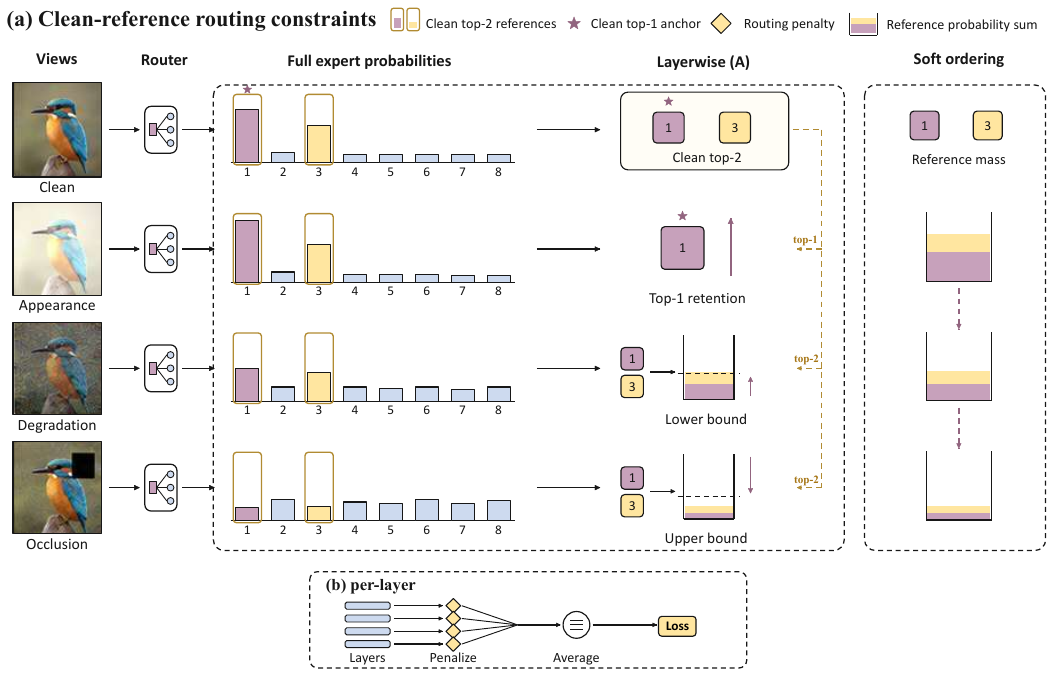}
\caption{The layerwise conditional routing constraint. (a) The clean view supplies a top-$k$ reference set and its highest-ranked anchor. Appearance retention acts on the anchor probability; degradation and occlusion use lower and upper bounds on full reference mass. Soft ordering compares the full reference masses across categories. (b) Penalties are evaluated in each adapted layer before averaging. Expert identities and probabilities are schematic.}
\label{fig:constraint}
\end{figure*}

\subsection{Layerwise Conditional Routing Constraint}
Ordered CESE computes each loss at every adapted layer before averaging (Fig.~\ref{fig:constraint}). With $[z]_+=\max(z,0)$, its retention terms are
\begin{equation}\label{eq:retention}
\begin{aligned}
\mathcal L_s&=-\frac{1}{LB}\sum_{\ell,i}\log q_{\ell i,a_{\ell i}}^s,\\
\mathcal L_d&=\frac{1}{LB}\sum_{\ell,i}[\rho_d-m_{\ell i}^d]_+,\\
\mathcal L_o&=\frac{1}{LB}\sum_{\ell,i}[m_{\ell i}^o-\rho_o]_+.
\end{aligned}
\end{equation}
The sums span $L$ layers and $B$ source images. Appearance retention anchors the highest-scoring clean expert. Degradation penalizes clean-set mass below $\rho_d$, while occlusion penalizes mass above $\rho_o$. These are a lower bound and an upper bound, respectively, rather than equality targets. The implementation floors probabilities at $10^{-8}$ for numerical stability.

The thresholds encode a soft prior. Uniform routing gives clean-set mass $k/E=0.25$ at the default budget. The degradation floor $\rho_d=0.40$ encourages greater retention; the occlusion upper bound $\rho_o=0.35$ permits residual clean affinity and replacement. The ordering loss relates the reference masses:
\begin{equation}\label{eq:order}
\begin{aligned}
\mathcal L_{\mathrm{ord}}={}&\frac{1}{LB}\sum_{\ell,i}[m_{\ell i}^d+\gamma_{sd}-m_{\ell i}^s]_+\\
&+\frac{1}{LB}\sum_{\ell,i}[m_{\ell i}^o+\gamma_{do}-m_{\ell i}^d]_+.
\end{aligned}
\end{equation}
Ordering uses the full clean reference mass, whereas appearance retention anchors one expert. Nonnegative margins favor appearance over degradation and degradation over occlusion at each layer, not across severity levels. A margin of 0.05 is five percentage points of probability mass. With $\rho_d-\rho_o=0.05$, satisfied retention bounds already imply the degradation--occlusion margin; ordering also couples violations. These soft constraints can remain violated for individual image--layer pairs after optimization.

\subsection{Classification and Within-Layer Balancing}
The classification loss for view $v$ is
\begin{equation}\label{eq:ceview}
\CE_v=-\frac{1}{B}\sum_{i=1}^B\log p_\theta(y_i\mid x_i^v).
\end{equation}
Clean and perturbed classification are combined as
\begin{equation}\label{eq:classification}
\mathcal L_{\mathrm{ce}}=\CE_c+\frac{\eta}{3}(\CE_s+\CE_d+\CE_o).
\end{equation}
At $\eta=1$, clean classification has three times each perturbation's weight (1 versus $1/3$). Balancing uses mean full router probabilities separately within each layer:
\begin{equation}\label{eq:balance}
\begin{aligned}
\bar q_{\ell e}&=\frac{1}{4B}\sum_{i=1}^B\sum_{v\in\mathcal V}q_{\ell i,e}^v,\\
\mathcal L_{\mathrm{bal}}&=\frac{E}{L}\sum_{\ell=1}^L\sum_{e=1}^E\bar q_{\ell e}^{\,2}.
\end{aligned}
\end{equation}
The scalar penalties are averaged only after utilization is evaluated within each layer. This avoids identifying equally numbered experts across layers or allowing their utilization imbalances to cancel. The penalty encourages uniform mean full-softmax probabilities within each layer. It does not require a uniform distribution for every image or guarantee uniform hard top-$k$ dispatch.

\subsection{Joint Optimization and Inference}
The complete training objective is
\begin{equation}\label{eq:objective}
\begin{aligned}
\mathcal L={}&\mathcal L_{\mathrm{ce}}+\lambda_s\mathcal L_s+\lambda_d\mathcal L_d+\lambda_o\mathcal L_o\\
&+\lambda_{\mathrm{ord}}\mathcal L_{\mathrm{ord}}+\lambda_b\mathcal L_{\mathrm{bal}}.
\end{aligned}
\end{equation}
The classification coefficient is one; $\eta$ controls the perturbed-view classification weight. The matched multiview control retains the same classification and within-layer balancing terms and sets the four conditional-routing coefficients to zero. This comparison measures the combined effect of the added constraints under the shared protocol in Section~\ref{sec:setup}. Inference uses one image and the router in~\eqref{eq:router}, without a clean reference or perturbation category. Both primary models activate two experts per adapter with the same architecture and active expert budget.

\subsection{Routing Diagnostics}
We measure discrete expert retention and soft probability mass separately:
\begin{equation}\label{eq:diagnostics}
\begin{aligned}
\Core_{\ell i}^v&=\frac{|C_{\ell i}\cap\mathcal E_\ell^k(x_i^v)|}{k},\\
\Repl_{\ell i}^v&=1-m_{\ell i}^v.
\end{aligned}
\end{equation}
Core measures overlap over all $k$ identities; $1-\Core$ is the replaced fraction. Repl is probability outside the clean set and can vary without identity changes. At each severity, diagnostics are averaged over images and adapted layers, with equal weights for corruption types within each category. If $\langle\cdot\rangle_S$ and $\langle\cdot\rangle_O$ are appearance and occlusion category means, their separation is
\begin{equation}\label{eq:gaps}
\begin{aligned}
\CDA_{\mathrm{core}}&=\langle\Core\rangle_S-\langle\Core\rangle_O,\\
\CDA_{\mathrm{repl}}&=\langle\Repl\rangle_O-\langle\Repl\rangle_S.
\end{aligned}
\end{equation}
Accuracy measures recognition; routing statistics describe expert responses. Offline probes use paired clean references. Layer-averaged diagnostic summaries do not imply that every layer satisfies the training constraints.

\section{Experiments and Results}
The main evaluation tests the layerwise formulation on CIFAR-100 with ViT-B/16. The primary comparison uses five paired seeds; component, routing, and expert-budget studies examine when the added constraints affect recognition. Additional dataset-specific protocols and unmatched adaptation references are reported separately in the supplement.

\subsection{Experimental Setup}\label{sec:setup}
\subsubsection{Architecture and optimization}
The frozen backbone is ViT-B/16~\cite{r17}. Its last four blocks use eight experts per adapter, two active experts, and bottleneck dimension 64, giving approximately 3.27M trainable CIFAR-100 parameters, including the head. Output projections start with zero weights and biases. Five initialization epochs precede two epochs of further training, which load the learned initialization checkpoint. Adapters, routers, and the head use AdamW with weight decay 0.05. Table~\ref{tab:settings} lists the primary settings; batch size counts source images, each supplying four views.

\begin{table}[!t]
\centering\caption{Primary layerwise Ordered CESE settings on CIFAR-100 with ViT-B/16. The classification coefficient is one. The matched MV control retains classification and balancing.}\label{tab:settings}
\footnotesize\setlength{\tabcolsep}{3pt}\renewcommand{\arraystretch}{1.1}
\begin{tabularx}{\columnwidth}{@{}p{0.43\columnwidth}X@{}}
\toprule
Setting & Value\\\midrule
Adapted blocks; $E$; $k$ & Last four; 8; 2\\
Bottleneck; residual scale & 64; $\alpha=0.1$\\
Source batch size & 8\\
Learning rate; schedule & $10^{-4}$; constant\\
Weight decay & 0.05\\
Initialization / further epochs & 5 / 2\\
$(\lambda_s,\lambda_d,\lambda_o)$ & $(0.02,0.005,0.01)$\\
$(\lambda_{\mathrm{ord}},\lambda_b)$ & $(0.02,0.05)$\\
$(\rho_d,\rho_o)$ & $(0.40,0.35)$\\
$(\gamma_{sd},\gamma_{do})$ & $(0.05,0.05)$\\
Classification & $\eta=1$ in~\eqref{eq:classification}\\
Crop / occlusion placement & Shared random crop and flip / random position\\
\bottomrule
\end{tabularx}
\end{table}

Each source image supplies brightness or contrast, noise or blur, and occlusion views, with severity sampled uniformly from levels 1 to 5. A random crop and horizontal flip are shared across the views, and a black occlusion square is randomly positioned. Inputs are resized and cropped to $224\times224$ pixels. Within each pair, Ordered CESE and Matched MV share architecture, initialization checkpoint, backbone state, view-generation protocol, optimization schedule, classification, within-layer balancing, and the validation selection rule. The conditional-routing penalties are the changed objective components.

\subsubsection{Datasets and endpoints}
CIFAR-100~\cite{r15} is the primary dataset. Synthetic evaluation includes brightness, contrast, Gaussian noise, blur, and occlusion; S5 denotes the highest evaluated severity. The primary three-operator S5 mean averages noise, blur, and occlusion. Matched consistency controls additionally report a five-operator mean including brightness and contrast.

Official CIFAR-100-C evaluation~\cite{r1} equally averages 19 corruption types at five severities (95 conditions, 10,000 images each), and separately reports the 19-type S5 mean. These 19 types comprise the conventional 15 plus Gaussian blur, saturation, spatter, and speckle noise. Tiny-ImageNet~\cite{r16}, ImageNet-100, DeiT-Small~\cite{r18}, and external distribution-shift evaluations use the separate protocols documented in the supplement.

\subsubsection{Selection, pairing, and reporting}
The official training set is stratified into 45,000 training and 5,000 validation images (450 and 50 per class; split seed 20260926). Clean validation accuracy selects checkpoints before official test and corruption evaluation. Primary seeds $\{0,1,2,3,4\}$ share initialization and backbone states within each pair. Matched consistency and component controls use the corresponding $\{0,1,2\}$ subset. Each tested expert budget is retrained with the seed count stated in Table~\ref{tab:origXIII}.

Accuracy is in percent, differences in percentage points, and variability is sample standard deviation across training seeds. Primary and budget comparisons use pointwise paired Student-$t$ 95\% intervals without multiplicity adjustment. Three-seed tables report means, sample standard deviations, and differences between displayed means. Training seeds define the replicate count. Separate unpaired, clean-test-selected references are retained only as descriptive results in the supplement and are not pooled with the primary evaluation.

\subsubsection{Reproducibility scope}
The reported evidence includes aggregate statistics, image diagnostics, and five seed-level outcomes for the follow-up CIFAR-100 comparison. Exact split indices, other run-level outcomes, training and evaluation code, checkpoints, and original experimental S1--S5 parameters are not distributed. The executed adjustments and exposed operator set of the follow-up protocol are not fully specified; its prospective design is not an execution record. The image illustration uses separate diagnostic parameters. No public code repository is provided.

\subsection{Primary Recognition and Routing Results}
\begin{figure*}[!tp]\centering
\includegraphics[width=\textwidth]{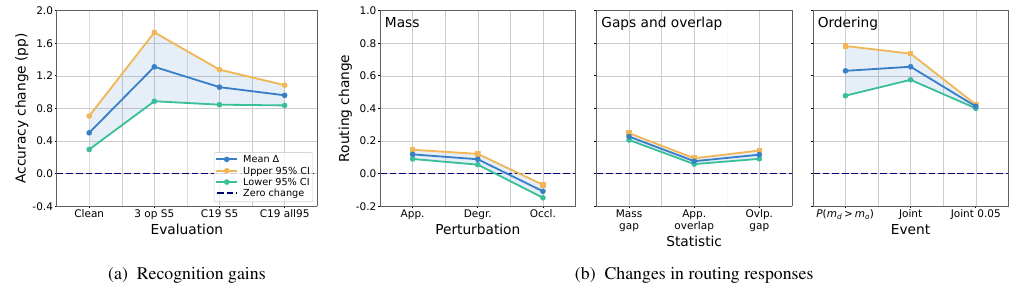}
\caption{Paired Ordered CESE minus Matched MV changes for CIFAR-100, ViT-B/16, $E=8$, $k=2$: (a) recognition in percentage points; (b) S5 routing in unit scale. Blue points are means; orange and teal points and shading mark pointwise paired Student-$t$ 95\% interval limits across five seeds. Connections are visual guides; dashed lines mark zero. App., Degr., Occl., and Ovlp. denote appearance, degradation, occlusion, and hard overlap. Gaps compare appearance with occlusion; ordering uses layer-averaged category masses per image.}\label{fig:paired}
\end{figure*}

Table~\ref{tab:origIV} and Fig.~\ref{fig:paired} show improvements of 0.50 clean to 1.31 synthetic S5 percentage points; all four pointwise paired 95\% intervals exclude zero. The shared architecture, initialization, view protocol, optimization, and active expert budget restrict this comparison to the added conditional penalties in this configuration.

  \begin{table*}[!tp]\centering
  \caption{Primary paired recognition evidence with validation selection, ViT-B/16, $E=8$, and $k=2$. Values are mean $\pm$ sample standard deviation across five seeds. $\Delta$ is Ordered CESE minus Matched MV in percentage points. Intervals are pointwise paired Student-$t$ 95\% intervals without adjustment for multiple comparisons.}\label{tab:origIV}
  \begingroup\footnotesize\setlength{\tabcolsep}{4pt}\renewcommand{\arraystretch}{1.12}%
  \begin{adjustbox}{max width=\textwidth}\begin{tabular}{@{}lcccc@{}}
\toprule
Endpoint & Matched MV & Ordered CESE & $\Delta$ & 95\% CI \\
\midrule
Clean test & $85.86 \pm 0.19$ & $86.36 \pm 0.08$ & $+0.5000$ & $[0.2948, 0.7052]$ \\
Synthetic 3-op S5 & $46.93 \pm 0.39$ & $48.24 \pm 0.24$ & $+1.3100$ & $[0.8869, 1.7331]$ \\
CIFAR-100-C, S5 & $62.54 \pm 0.20$ & $63.60 \pm 0.10$ & $+1.0600$ & $[0.8449, 1.2751]$ \\
CIFAR-100-C, all severities & $72.02 \pm 0.10$ & $72.98 \pm 0.10$ & $+0.9600$ & $[0.8358, 1.0842]$ \\
\bottomrule
\end{tabular}
\end{adjustbox}%
  \endgroup\end{table*}

At severity 5, Table~\ref{tab:origVI} evaluates 10,000 official test source images. Full-softmax reference mass and hard identity overlap average images and layers, weighting operators equally within categories. Ordering tests per-image category masses averaged over layers, with and without two 0.05 margins. Ordered CESE increases appearance mass and overlap, decreases occlusion mass, and places degradation between them. The appearance--occlusion mass gap changes from $-0.0252$ to $0.2014$, with a positive paired interval for the difference. Both probability allocation and discrete expert retention change.

  \begin{table*}[!tp]\centering
  \caption{Test routing at severity 5 with validation selection. Values are mean $\pm$ sample standard deviation across five seeds and use unit scale. $\Delta$ is Ordered CESE minus Matched MV. Intervals are pointwise paired Student-$t$ 95\% intervals without multiplicity adjustment. Ordering is tested after averaging category masses across layers for each image.}\label{tab:origVI}
  \begingroup\footnotesize\setlength{\tabcolsep}{4pt}\renewcommand{\arraystretch}{1.12}%
  \begin{adjustbox}{max width=\textwidth}\begin{tabular}{@{}lcccc@{}}
\toprule
Statistic & Matched MV & Ordered CESE & $\Delta$ & 95\% CI \\
\midrule
Appearance reference mass & $0.4406 \pm 0.0233$ & $0.5579 \pm 0.0221$ & $+0.1173$ & $[0.0891, 0.1455]$ \\
Degradation reference mass & $0.3639 \pm 0.0235$ & $0.4513 \pm 0.0247$ & $+0.0874$ & $[0.0542, 0.1206]$ \\
Occlusion reference mass & $0.4658 \pm 0.0256$ & $0.3565 \pm 0.0361$ & $-0.1093$ & $[-0.1492, -0.0694]$ \\
Appearance minus occlusion mass gap & $-0.0252 \pm 0.0100$ & $0.2014 \pm 0.0180$ & $+0.2266$ & $[0.2058, 0.2474]$ \\
Appearance hard overlap & $0.6711 \pm 0.0145$ & $0.7466 \pm 0.0143$ & $+0.0755$ & $[0.0576, 0.0934]$ \\
Appearance minus occlusion overlap gap & $0.0269 \pm 0.0223$ & $0.1424 \pm 0.0183$ & $+0.1155$ & $[0.0899, 0.1411]$ \\
$P(m^s>m^d)$ & $0.7672 \pm 0.0795$ & $0.9024 \pm 0.0297$ & $+0.1352$ & $[0.0734, 0.1970]$ \\
$P(m^d>m^o)$ & $0.1280 \pm 0.0759$ & $0.7582 \pm 0.0469$ & $+0.6302$ & $[0.4777, 0.7827]$ \\
Joint order, no margin & $0.0339 \pm 0.0223$ & $0.6893 \pm 0.0424$ & $+0.6554$ & $[0.5751, 0.7357]$ \\
Joint order, 0.05 margins & $0.0019 \pm 0.0008$ & $0.4138 \pm 0.0102$ & $+0.4119$ & $[0.4002, 0.4236]$ \\
\bottomrule
\end{tabular}
\end{adjustbox}%
  \endgroup\end{table*}

Joint ordering holds on 68.93\% of images without margins and 41.38\% with both 0.05 margins. Requiring every operator pair and layer to satisfy both margins gives zero frequency for both methods at S5. Satisfaction therefore depends on the event and aggregation used in reporting; the layerwise training objective does not guarantee universal layerwise satisfaction. The qualitative expert-frequency illustration is retained in the supplement because its layer, seed aggregation, class ordering, normalization, and expert alignment are unspecified. Quantitative comparisons rely on Table~\ref{tab:origVI}.

\subsection{Expert Set Interventions}
At synthetic S5, we intervene on every adapted layer of the five primary models while retaining two active experts. Interventions use uniform aggregation weights, clean reference identities, or fixed random identities; the latter two use both router and uniform weights. Three random draws are averaged within each training seed before statistics are computed across seeds.

  \begin{table}[!tp]\centering
  \caption{Accuracy changes under expert interventions at severity 5, relative to learned routing. Results average brightness, contrast, noise, blur, and occlusion. Values are mean $\pm$ sample standard deviation in percentage points across five training seeds.}\label{tab:origIX}
  \begingroup\footnotesize\setlength{\tabcolsep}{3pt}\renewcommand{\arraystretch}{1.12}%
  \begin{adjustbox}{max width=\columnwidth}\begin{tabular}{@{}lcc@{}}
\toprule
Intervention & Matched MV & Ordered CESE \\
\midrule
Learned IDs, uniform weights & $-2.35 \pm 0.10$ & $-2.37 \pm 0.05$ \\
Clean reference IDs, router weights & $-1.65 \pm 0.94$ & $-1.49 \pm 0.96$ \\
Clean reference IDs, uniform weights & $-3.71 \pm 0.53$ & $-3.55 \pm 0.54$ \\
Random IDs, router weights & $-10.66 \pm 0.53$ & $-11.06 \pm 0.62$ \\
Random IDs, uniform weights & $-11.53 \pm 0.44$ & $-11.90 \pm 0.53$ \\
\bottomrule
\end{tabular}
\end{adjustbox}%
  \endgroup\end{table}

Table~\ref{tab:origIX} shows larger losses from random identities than from uniform weights on learned identities. Reusing clean identities also lowers accuracy, favoring routes selected for the corrupted input. Similar effects in both models establish dependence on expert identities and aggregation weights across the adapted layers; they do not establish that Ordered CESE uniquely produces useful expert specialization.

\subsection{Matched Consistency and Component Controls}\label{sec:controls}
Table~\ref{tab:origXI} uses common seeds 0 to 2 and the corresponding primary models. Branches share initialization, four views, a two-epoch schedule, classification, and balancing. Validation selects checkpoints; test data assess accuracy. Weights are fixed without equal-budget validation tuning.

The PRC regularizer port applies correlations to router probabilities at the image level in the matched adapter architecture~\cite{r8}. Let $Q_\ell^v\in\mathbb R^{B\times E}$ contain probabilities at layer $\ell$. For each clean and perturbed pair, it forms $S=(E/B)(Q_\ell^c)^\top Q_\ell^v$ and computes
\begin{equation}\label{eq:prc}
\frac{1}{E}\sum_e(1-S_{ee})^2+\frac{10}{E(E-1)}\sum_{e\ne f}S_{ef}^2.
\end{equation}
The port averages three view pairs and four layers with weight 0.005. Correlations use the physical batch of eight source images without centering or standardization, with gradients through both views. Classification and balancing remain active. No weight search is performed. Batch-estimate stability and loss/router-gradient scales are unverified, limiting conclusions about effective regularization strength.

Uniform router KL matches each perturbed routing distribution to a detached clean distribution. Prediction JS constrains four class distributions without full AugMix augmentation-chain mixing. Their fixed weights are 0.05 and 1.0, respectively. The supplement defines the objectives and supplies additional recognition and routing statistics. Equal-candidate, validation-only tuning and gradient measurements remain needed.

  \begin{table*}[!tp]\centering
  \caption{Recognition on seeds $\{0,1,2\}$ with validation selection, matched sparse adapters, and four views. Values are mean $\pm$ sample standard deviation in percent. PRC is the regularizer port; Prediction JS does not include full AugMix. Weights are fixed without equal-budget validation tuning. The 3-op S5 mean uses noise, blur, and occlusion; 5-op also includes brightness and contrast. C19 all95 averages 19 types and five severities. Dashes mark unevaluated endpoints. ``Without ordering'' retains category targets.}\label{tab:origXI}
  \begingroup\footnotesize\setlength{\tabcolsep}{4pt}\renewcommand{\arraystretch}{1.12}%
  \begin{adjustbox}{max width=\textwidth}\begin{tabular}{@{}lcccc@{}}
\toprule
Variant & Clean test & 3-op S5 & 5-op S5 & C19 all95 \\
\midrule
Matched MV & $85.75 \pm 0.15$ & $46.80 \pm 0.48$ & $60.64 \pm 0.27$ & $72.03 \pm 0.14$ \\
PRC regularizer port & $85.81 \pm 0.20$ & $46.71 \pm 0.34$ & $60.56 \pm 0.18$ & $72.00 \pm 0.07$ \\
Uniform router KL & $85.92 \pm 0.15$ & $46.75 \pm 0.14$ & $60.59 \pm 0.16$ & $72.06 \pm 0.19$ \\
Prediction JS (four views) & $85.93 \pm 0.14$ & $47.43 \pm 0.23$ & $61.08 \pm 0.15$ & $72.32 \pm 0.12$ \\
Full Ordered CESE & $86.33 \pm 0.09$ & $48.29 \pm 0.29$ & $61.74 \pm 0.13$ & $73.00 \pm 0.13$ \\
Without ordering & $85.94 \pm 0.29$ & $46.88 \pm 0.19$ & $60.70 \pm 0.15$ & --- \\
Without appearance retention & $85.95 \pm 0.14$ & $46.94 \pm 0.26$ & $60.73 \pm 0.16$ & --- \\
Without degradation retention & $85.92 \pm 0.18$ & $46.90 \pm 0.24$ & $60.73 \pm 0.20$ & --- \\
Without occlusion upper bound & $85.96 \pm 0.16$ & $46.90 \pm 0.18$ & $60.72 \pm 0.11$ & --- \\
Appearance retention only & $85.98 \pm 0.20$ & $46.96 \pm 0.19$ & $60.77 \pm 0.13$ & --- \\
\bottomrule
\end{tabular}
\end{adjustbox}%
  \endgroup\end{table*}

\begin{figure*}[!tp]\centering
\includegraphics[width=0.93\textwidth]{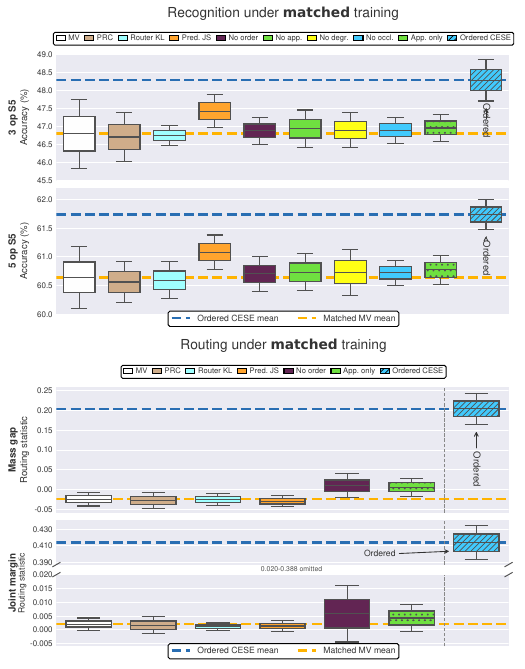}
\caption{Matched CIFAR-100 results with seeds 0 to 2 and validation selection. Top rows: three- and five-operator S5 accuracy (Table~\ref{tab:origXI}). Bottom rows: appearance--occlusion mass gap and joint satisfaction of both 0.05 margins (Supplementary Table~\ref{tab:origXIX}), in unit scale. Category masses are averaged across layers per image before testing margins. Boxes, center lines, and capped whiskers show mean $\pm$ SD, mean, and mean $\pm2$ SD, respectively; these are descriptive ranges. The joint-margin axis omits 0.020--0.388. Blue and orange dashed lines mark Ordered CESE and Matched MV means.}\label{fig:controls}
\end{figure*}

Ordered CESE has the highest displayed mean accuracy on all four endpoints among these fixed-weight implementations. Against Prediction JS, differences are 0.86, 0.66, and 0.68 percentage points on three-operator S5, five-operator S5, and all 95 CIFAR-100-C conditions. These three-seed differences do not establish superiority after equal-budget tuning. The full objective also shows greater separation in reference mass and hard overlap (Fig.~\ref{fig:controls}; Supplementary Tables~\ref{tab:origXIX} and~\ref{tab:origXX}).

Component ablations retain all views and remove the named loss term. Removing explicit ordering reduces the three-operator S5 mean from 48.29\% to 46.88\% in this matched comparison. However, the degradation floor $\rho_d=0.40$ and occlusion bound $\rho_o=0.35$ already imply a 0.05 degradation--occlusion margin when satisfied. This ablation tests the explicit margin penalty, not the removal of the entire category prior. Appearance-only retention removes degradation, occlusion, and ordering penalties. Supplementary Table~\ref{tab:origXVI} reports a separate component protocol and is not pooled with these results.

\subsection{Retraining across Expert Budgets}
Each budget in Table~\ref{tab:origXIII} is retrained from its own initialization with five paired seeds and validation selection. The largest three-operator S5 gain occurs at $(E,k)=(8,2)$; the smaller gain at $(8,1)$ also has a positive pointwise 95\% interval. Intervals for $(8,4)$, $(4,2)$, and $(16,2)$ include zero. These results identify the tested configuration in which the strongest gain occurs, rather than a uniform benefit across sparse budgets.

  \begin{table*}[!tp]\centering
  \caption{Retrained expert budgets under validation selection. Accuracy is mean $\pm$ sample standard deviation across the stated paired seeds. $\Delta$ S5 is Ordered CESE minus Matched MV for the three-operator mean at severity 5. Intervals are pointwise paired 95\% intervals. Reported differences are preserved at source precision.}\label{tab:origXIII}
  \begingroup\footnotesize\setlength{\tabcolsep}{4pt}\renewcommand{\arraystretch}{1.12}%
  \begin{adjustbox}{max width=\textwidth}\begin{tabular}{@{}lcccccc@{}}
\toprule
$E$ & $k$ & Seeds & MV clean & Ordered clean & MV / Ordered 3-op S5 & $\Delta$ S5 [95\% CI] \\
\midrule
$8$ & $1$ & $5$ & $85.40 \pm 0.25$ & $85.47 \pm 0.19$ & $44.37 \pm 0.06 / 44.62 \pm 0.20$ & $+0.2500 [0.0293, 0.4707]$ \\
$8$ & $2$ & $5$ & $85.86 \pm 0.19$ & $86.36 \pm 0.08$ & $46.93 \pm 0.39 / 48.24 \pm 0.24$ & $+1.3100 [0.8869, 1.7331]$ \\
$8$ & $4$ & $5$ & $86.02 \pm 0.37$ & $86.06 \pm 0.29$ & $47.09 \pm 0.70 / 47.01 \pm 0.92$ & $-0.08 [-0.64, 0.48]$ \\
$4$ & $2$ & $5$ & $85.96 \pm 0.21$ & $85.93 \pm 0.20$ & $47.14 \pm 0.28 / 46.90 \pm 0.54$ & $-0.23 [-0.99, 0.53]$ \\
$16$ & $2$ & $5$ & $85.98 \pm 0.27$ & $85.99 \pm 0.12$ & $46.79 \pm 0.78 / 46.82 \pm 0.67$ & $+0.03 [-0.28, 0.34]$ \\
\bottomrule
\end{tabular}
\end{adjustbox}%
  \endgroup\end{table*}

\begin{figure*}[!tp]\centering
\includegraphics[width=\textwidth]{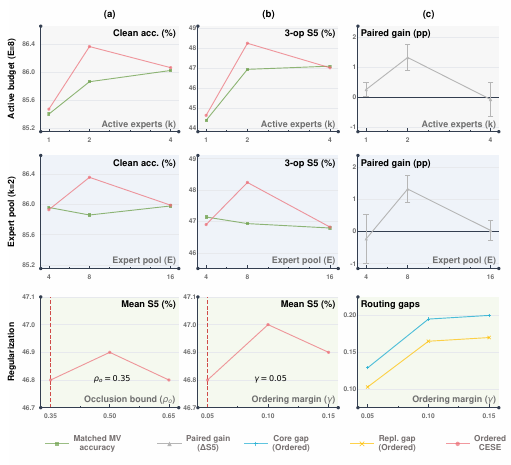}
\caption{Expert budget and parameter sensitivity on CIFAR-100. Rows 1--2 show five-seed paired retraining with validation selection (Table~\ref{tab:origXIII}), varying $k$ at $E=8$ and $E$ at $k=2$. Columns (a,b) show clean and three-operator S5 accuracy; (c) shows reported gains and pointwise paired Student-$t$ 95\% intervals. Row 3 uses seed 0 under a separate layerwise protocol (Supplementary Table~\ref{tab:origXVII}), varying $\rho_o$ at $\gamma=0.05$ or $\gamma$ at $\rho_o=0.35$. Accuracy is in percent, gains in percentage points, and routing gaps in unit scale. Lines are visual guides. The budget slices share $(E,k)=(8,2)$; the parameter slices share $(\rho_o,\gamma)=(0.35,0.05)$.}\label{fig:budgets}
\end{figure*}

Figure~\ref{fig:budgets} also shows seed-0 sweeps of the occlusion bound and common margin under a separate formulation-A configuration with a different batch size and ordering weight. Other coefficients remain fixed. Those sweeps describe local sensitivity for one seed. The supplement separately changes inference $k$ on fixed checkpoints; this changes both the executed experts and normalized aggregation weights and is distinct from retraining each architecture.

\subsection{Follow-up Order and Held-Out Tests}
The adjusted follow-up protocol has separate exposed and held-out S5 endpoints and does not replace the primary experiment. Supplementary Table~\ref{tab:origXII} compares six fixed orders. The default $s>d>o$ and reverse $o>d>s$ gain 0.80 and 0.60 exposed-S5 percentage points over their multiview control, with positive reported intervals; the largest displayed fixed-order gain is 0.90 for $d>s>o$. The intervals compare each order with MV, not orders with one another. They do not establish a uniquely preferred direction.

Full CESE-A gains 1.00 exposed-S5 percentage point on CIFAR-100, but the 0.40 held-out gain has an interval containing zero (Supplementary Table~\ref{tab:origXXII}). Tiny-ImageNet exposed and held-out intervals also contain zero. Severity-resolved contrast and Gaussian-noise tests provide no positive interval for the S1--S5 mean (Supplementary Table~\ref{tab:origXXIII}). Five CIFAR-100 seed records reproduce the reported paired S5 intervals; some threshold settings fall below MV. The executed follow-up adjustments and exclusions are incompletely documented, so these records do not establish transfer under one fully specified shared recipe.

\subsection{Inference Efficiency}
Seed-0 models with $E=8$, $k=2$ are benchmarked on an NVIDIA GeForce RTX 4090 with AMP, batch size 32, 10 warmup forwards, and 50 synchronized timed forwards. GPU-resident inputs exclude loading and host transfer. Matched MV and Ordered CESE have median latency 1.460 and 1.409 ms/image and peak allocated memory 565.38 and 565.58 MB, respectively. These forward measurements indicate comparable inference cost. Initialization and total training costs are unreported; trainable parameter counts alone cannot establish training efficiency.

\section{Discussion}
\subsection{Conditional Retention and Its Empirical Scope}
Ordered CESE makes clean-expert retention depend on the perturbation category. The main benefit is observed for the combined layerwise constraint in the primary paired CIFAR-100 setting. The component results support assessing the added terms under shared training, but interactions between terms remain: removing explicit ordering retains the category bounds. Follow-up fixed-order tests do not identify $s>d>o$ as uniquely preferred, and learned-order results are not reported.

\subsection{Probabilities, Executed Experts, and Recognition}
The increase in appearance overlap records a change in discrete routing. Interventions establish the functional relevance of selected identities in both models. Full-softmax mass alone is insufficient to establish such a change: hold selected logits and expert outputs fixed and increase a logit outside both the clean and selected sets without changing top-$k$. Reference mass falls through the full-softmax denominator, while selected weights and adapter output remain fixed. Soft and hard diagnostics are therefore complementary.

The offline probe study in Supplementary Table~\ref{tab:origX} further limits the interpretation. Routing features contain perturbation information, but the reported mean LOCO severity $R^2$ values are negative for routing and joint features in both models, and neither improves failure detection over confidence features. Category separation should not be treated as a general robustness or reliability score. Within-layer probability balancing likewise does not establish balanced hard dispatch; diagnosing actual expert concentration requires per-layer selection frequencies.

\subsection{Limits and Controlled Extensions}
Gains vary across expert budgets, and follow-up records establish neither stable Tiny-ImageNet nor held-out gains. Unmatched adaptation references and fixed-weight consistency controls limit comparative claims. The other 12 CIFAR-100-C types in the supplementary dataset-comparison table are an exploratory test grouping, not a controlled exclusion from every training stage. Shared-recipe transfer, matched Adapter-512 training, validation-only control tuning, and total training-cost accounting remain needed.

The effect of cross-layer aggregation requires a separate controlled comparison that changes only whether layer-local routing statistics are averaged before their penalties are evaluated. Classification, retention functions, within-layer balancing, coefficients, architecture, and training settings must remain fixed. No such result is reported here. The supplement gives the precise comparison and distinguishes the corrected within-layer balancing definition from the original exploratory configuration's historical measurements.

\section{Conclusion}
Ordered CESE introduces category-conditioned constraints on the retention of clean-view experts in sparse visual adapters. The layerwise objective combines appearance anchoring, asymmetric bounds for degradation and occlusion, and soft ordering of full clean-reference mass. It permits perturbation-dependent expert replacement while preserving the architecture and hard top-$k$ inference budget. In the primary five-seed CIFAR-100 experiment with ViT-B/16, eight experts, and two active experts, the combined constraints improve clean accuracy by 0.50 percentage points and mean CIFAR-100-C accuracy by 0.96 points over matched multiview training. Routing analysis records changes in probability allocation and selected expert identities, but these quantities do not replace recognition accuracy. Gains vary across expert budgets, and follow-up tests establish neither a uniquely preferred category order nor stable Tiny-ImageNet or held-out improvements. Broader transfer and the effect of cross-layer aggregation require separately controlled evaluation.

\FloatBarrier
\IEEEtriggeratref{39}


\clearpage
\setcounter{section}{0}
\setcounter{subsection}{0}
\setcounter{subsubsection}{0}
\setcounter{figure}{0}
\setcounter{table}{0}
\setcounter{equation}{0}
\renewcommand{\thesection}{S\arabic{section}}
\renewcommand{\thesubsection}{\thesection.\Alph{subsection}}
\renewcommand{\thetable}{S\arabic{table}}
\renewcommand{\thefigure}{S\arabic{figure}}
\renewcommand{\theequation}{S\arabic{equation}}
\renewcommand{\theHsection}{supp.\arabic{section}}
\renewcommand{\theHsubsection}{\theHsection.\arabic{subsection}}
\renewcommand{\theHsubsubsection}{\theHsubsection.\arabic{subsubsection}}
\renewcommand{\theHfigure}{supp.\arabic{figure}}
\renewcommand{\theHtable}{supp.\arabic{table}}
\renewcommand{\theHequation}{supp.\arabic{equation}}
\makeatletter
\setlength{\@dblfptop}{0pt}
\makeatother
\twocolumn[{%
  \phantomsection
  \pdfbookmark[0]{Supplementary Material}{supplement-start}
  \begin{center}
    {\LARGE Supplementary Material\par}
    \vspace{6pt}
    {\large Perturbation-Prior Routing Regularization\\
      for Sparse Visual Expert Adapters\par}
  \end{center}
  \vspace{12pt}
}]

This supplement records the alternative configuration B, additional experiments under separate protocols, and diagnostic analyses. The main article defines and evaluates the layerwise formulation A. The original B results retain their original pooled-balancing protocol; they do not evaluate the corrected layerwise balancing term specified below. Tables preserve the reported numerical results and their protocol qualifications. References in square brackets refer to the main article's reference list.

\section{Alternative Configuration B and the Scope of Aggregation Comparisons}
\label{sec:alternativeB}

\subsection{Original Reported Definition}
\label{sec:Boriginal}

Configuration B changes several aspects of A simultaneously. It averages clean-reference probability mass across layers before evaluating its conditional losses, replaces the appearance anchor loss and the occlusion upper-bound loss, and changes classification weighting, balancing, and training settings. We retain its original definition to identify the protocol associated with the historical numerical results. These results provide no controlled estimate of the effect of cross-layer aggregation alone.

Let $B$ denote the number of source images in a minibatch, $L$ the number of adapted layers, $E$ the number of experts per layer, and $\mathcal V=\{c,s,d,o\}$ the clean, appearance, degradation, and occlusion views. At layer $\ell$, the clean view defines $C_{\ell i}$ and its highest-ranked expert $a_{\ell i}$, as in the main method. Let $q_{\ell i,e}^v$ be the full-softmax probability of expert $e$ for view $v$, and let
\begin{equation}
 m_{\ell i}^v=\sum_{e\in C_{\ell i}}q_{\ell i,e}^v,
 \qquad
 \bar m_i^v=\frac1L\sum_{\ell=1}^{L}m_{\ell i}^v.
 \label{eq:Bmass}
\end{equation}
The reference sets are local to their respective layers. Averaging these scalar retention statistics does not identify experts across layers.

The original B retention terms are
\begin{align}
 \mathcal L_s^B&=\frac1B\sum_i(1-\bar m_i^s),\nonumber\\
 \mathcal L_d^B&=\frac1B\sum_i[\rho_d-\bar m_i^d]_+,\label{eq:Bretention}\\
 \mathcal L_o^B&=\frac1B\sum_i(\bar m_i^o-\rho_o)^2.\nonumber
\end{align}
Here $[z]_+=\max(z,0)$. The appearance term retains probability on the entire clean top-$k$ set and permits redistribution within that set; A instead anchors the clean top-1 expert through a negative logarithm. The degradation term is a lower-bound hinge. The occlusion term penalizes deviations on both sides of $\rho_o$, whereas A permits any reference mass below its upper bound.

B applies ordering hinges after averaging layer masses:
\begin{align}
 \mathcal L_{\mathrm{ord}}^B
 &=\frac1B\sum_i[\bar m_i^d+\gamma_{sd}-\bar m_i^s]_+\nonumber\\
 &\quad+\frac1B\sum_i[\bar m_i^o+\gamma_{do}-\bar m_i^d]_+.
 \label{eq:Border}
\end{align}
Layer responses can therefore offset one another before a hinge is evaluated. This changes the level at which a constraint is imposed, independently of the additional changes to appearance and occlusion penalties.

Writing $\mathrm{CE}_v$ for the per-view classification loss defined in main Eq.~\eqref{eq:ceview}, B uses
\begin{equation}
 \mathcal L_{\mathrm{ce}}^B=\frac14\sum_{v\in\mathcal V}\mathrm{CE}_v.
 \label{eq:Bclassification}
\end{equation}
Each view has weight $1/4$. A's classification coefficients sum to $2$ at $\eta=1$, with clean weight $1$ and each perturbation weight $1/3$. Thus both the relative view weights and the total classification scale differ.

The original balancing term first computes mean probabilities within each layer and then pools by numerical expert index across layers:
\begin{align}
 \bar q_{\ell e}&=\frac1{4B}\sum_{i=1}^{B}\sum_{v\in\mathcal V}q_{\ell i,e}^v,
 \qquad
 \bar q_e=\frac1L\sum_{\ell=1}^{L}\bar q_{\ell e},\nonumber\\
 \mathcal L_{\mathrm{bal}}^{B,\mathrm{pool}}
 &=\sum_{e=1}^{E}\left(\bar q_e-\frac1E\right)^2.
 \label{eq:BbalanceOriginal}
\end{align}
The historical B objective is
\begin{align}
 \mathcal L^{B,\mathrm{pool}}
 &=\mathcal L_{\mathrm{ce}}^B+\lambda_s^B\mathcal L_s^B
   +\lambda_d^B\mathcal L_d^B+\lambda_o^B\mathcal L_o^B\nonumber\\
 &\quad+\lambda_{\mathrm{ord}}^B\mathcal L_{\mathrm{ord}}^B
   +\lambda_b^B\mathcal L_{\mathrm{bal}}^{B,\mathrm{pool}}.
 \label{eq:BobjectiveOriginal}
\end{align}
Its matched multiview control retains the same classification and pooled-balancing terms and removes the four conditional penalties. A within-B comparison therefore evaluates those penalties under the B protocol, not the effect of changing A's aggregation rule.

  \begin{table*}[!tp]\centering
  \caption{Objective differences between main formulation A and the original, historical configuration B. The B column records the pooled-balancing protocol used for the reported B results. Multiple components change jointly; this comparison is not an aggregation-only ablation. The corrected layerwise balancing term in Eq.~\eqref{eq:BbalanceCorrected} has not been evaluated.}\label{tab:origII}
  \begingroup\footnotesize\setlength{\tabcolsep}{4pt}\renewcommand{\arraystretch}{1.12}%
  \begin{adjustbox}{max width=\textwidth}\begin{tabularx}{\linewidth}{@{}p{0.19\linewidth}XX@{}}
\toprule
Component & Main formulation A & Historical configuration $B_{\rm pool}$ \\
\midrule
Main application & CIFAR-100 with ViT-B/16 & Tiny-ImageNet, ImageNet-100 (including its subset aligned with ObjectNet), and second backbone protocols \\
Appearance penalty & Negative log probability of the clean expert ranked top 1 & One minus mass on the clean top-$k$ set \\
Degradation penalty & Lower bound hinge at each layer & Lower bound hinge on mass averaged across layers \\
Occlusion penalty & Upper bound hinge at each layer & Squared deviation from a target mass \\
Ordering penalty & Apply hinges before averaging layers & Average layer masses before applying hinges \\
Classification & Clean weight 1; each perturbation $\eta/3$ ($\eta=1$) & Equal weight $1/4$ for each of four views \\
Load balancing & Square mean probabilities within each layer, then average layers & Pool probabilities across layers, then penalize deviation from uniformity \\
\bottomrule
\end{tabularx}
\end{adjustbox}%
  \endgroup\end{table*}

\subsection{Original Training Settings}

Table~\ref{tab:origIII} records the settings associated with the two original configurations. AdamW uses learning rate $10^{-4}$ and weight decay $0.05$. Batch size counts source images, each supplying four views. A uses a residual scale of $0.1$, source batch size $8$, a constant learning rate, and a shared random crop and horizontal flip. B uses residual scale $1.0$, source batch size $64$ ($128$ for DeiT-Small), a $0.2$-epoch warmup followed by cosine decay, and center cropping. The routing coefficients also differ.

Each source image supplies an appearance view using brightness or contrast, a degradation view using noise or blur, and an occlusion view. Severity is sampled uniformly from levels 1 to 5. A randomly positions the black occlusion square; B centers it. Inputs are resized and cropped to $224\times224$ pixels. The original experimental S1--S5 transformation parameters are not distributed; the separately specified visual examples in Section~\ref{sec:visuals} are diagnostic illustrations.

CIFAR-100, Tiny-ImageNet, the ObjectNet-aligned split, and DeiT-Small use five initialization epochs followed by two further training epochs. ImageNet-100 uses five plus two epochs for seed 0 and three plus one for seeds 1 and 2. Each method pair shares its corresponding initialization and schedule. These protocol-specific stages must be distinguished from the separate two-epoch adaptation references and the adjusted follow-up experiments below.

  \begin{table*}[!tp]\centering
  \caption{Original settings for formulation A and historical configuration B. These settings accompany different objectives and are not a controlled aggregation comparison. B uses the original pooled-balancing loss. Five adjustable coefficients are listed; the classification coefficient in the complete objective is one. Separate studies state their own configurations.}\label{tab:origIII}
  \begingroup\footnotesize\setlength{\tabcolsep}{4pt}\renewcommand{\arraystretch}{1.12}%
  \begin{adjustbox}{max width=\textwidth}\begin{tabularx}{\linewidth}{@{}p{0.25\linewidth}XX@{}}
\toprule
Setting & Main A: CIFAR-100 / ViT-B/16 & Historical $B_{\rm pool}$: datasets / DeiT-Small \\
\midrule
Routing objective & Main formulation A & Original configuration $B_{\rm pool}$ \\
Adapter residual scale $\alpha$ & $0.1$ & $1.0$ \\
Source image batch size & $8$ & 64; 128 for DeiT-Small \\
Learning rate & $10^{-4}$ & $10^{-4}$ \\
Learning rate schedule & Constant & 0.2-epoch warmup, then cosine decay \\
Routing coefficients & $\lambda_s=0.02$, $\lambda_d=0.005$, $\lambda_o=0.01$, $\lambda_{\rm ord}=0.02$, $\lambda_b=0.05$ & $\lambda_s=0.05$, $\lambda_d=0.05$, $\lambda_o=0.05$, $\lambda_{\rm ord}=0.10$, $\lambda_b=0.005$ \\
Degradation threshold $\rho_d$ & $0.40$ & $0.40$ \\
Occlusion threshold/target $\rho_o$ & 0.35 (upper bound) & 0.35 (squared-error target) \\
Margins $(\gamma_{sd},\gamma_{do})$ & $(0.05,0.05)$ & $(0.05,0.05)$ \\
Classification weighting & $\eta=1$ in main~\eqref{eq:classification} & Equal mean of four view losses \\
Training crop & Shared random crop and horizontal flip & Center crop \\
\bottomrule
\end{tabularx}
\end{adjustbox}%
  \endgroup\end{table*}

\subsection{Corrected Layerwise Balancing: Not Yet Evaluated}
\label{sec:Bcorrection}

Experts are parameterized independently at each adapted layer. The model defines no correspondence between expert $e$ in one layer and expert $e$ in another. Pooling their probabilities by numerical index can mask concentration within individual layers. The corrected formulation therefore balances each layer separately and averages the resulting scalar penalties:
\begin{equation}
 \mathcal L_{\mathrm{bal}}^{B,\mathrm{layer}}
 =\frac1L\sum_{\ell=1}^{L}\sum_{e=1}^{E}
   \left(\bar q_{\ell e}-\frac1E\right)^2.
 \label{eq:BbalanceCorrected}
\end{equation}
No cross-layer alignment of expert identities is required. Independent renumbering of the experts within any layer leaves this loss unchanged.

The distinction follows directly from a variance decomposition. With $\mathbf u=(1/E,\ldots,1/E)$, $\bar{\mathbf q}_\ell=(\bar q_{\ell1},\ldots,\bar q_{\ell E})$, and $\bar{\mathbf q}=L^{-1}\sum_\ell\bar{\mathbf q}_\ell$,
\begin{align}
 \frac1L\sum_\ell\|\bar{\mathbf q}_\ell-\mathbf u\|_2^2
 &=\|\bar{\mathbf q}-\mathbf u\|_2^2\nonumber\\
 &\quad+\frac1L\sum_\ell
        \|\bar{\mathbf q}_\ell-\bar{\mathbf q}\|_2^2.
 \label{eq:balanceDecomposition}
\end{align}
The original pooled term omits the second term. A low pooled penalty therefore need not indicate balanced utilization within every layer.

For an illustrative limiting distribution at the default $L=4$, $E=8$, and $k=2$, let layer $\ell$ allocate probability $1/2$ to each numerical index in $\{2\ell-1,2\ell\}$ and zero elsewhere. Each layer concentrates entirely on two experts, but averaging across the four layers gives $1/8$ at every index and zero pooled penalty. Equation~\eqref{eq:BbalanceCorrected} instead equals $3/8$. This example demonstrates a possible failure of the pooled criterion; it is not a measurement of the reported models. Full-softmax probabilities can approach the example arbitrarily closely.

Equation~\eqref{eq:BbalanceCorrected} preserves B's squared-deviation convention. Its relation to A's balancing term in main Eq.~\eqref{eq:balance} is
\begin{equation}
 \mathcal L_{\mathrm{bal}}^{B,\mathrm{layer}}
 =\frac{\mathcal L_{\mathrm{bal}}^{A}-1}{E}.
 \label{eq:balanceScale}
\end{equation}
Consequently, the numerical balancing coefficients cannot be compared without accounting for normalization and classification scale.

The corrected objective replaces only $\mathcal L_{\mathrm{bal}}^{B,\mathrm{pool}}$ in Eq.~\eqref{eq:BobjectiveOriginal} with $\mathcal L_{\mathrm{bal}}^{B,\mathrm{layer}}$. Its matched multiview control must make the same replacement. \emph{Neither corrected branch has been evaluated in the supplied experiments.} All numerical B and MV-B records in this supplement remain associated with the original pooled term; they are not relabeled as results for the correction.

Layerwise mean-probability balancing encourages balanced soft utilization. It does not require a uniform distribution for each image or guarantee balanced hard top-$k$ selection. A future diagnostic should also report normalized selection frequencies within every layer, for example
\begin{equation}
 f_{\ell e}=\frac1{4Bk}\sum_{i=1}^{B}\sum_{v\in\mathcal V}
 \mathbb I\{e\in\mathcal E_\ell^k(x_i^v)\}.
 \label{eq:hardFrequency}
\end{equation}
No new per-layer frequency measurements are inferred from the aggregate tables.

\subsection{An Aggregation-Only Comparison: Prospective Specification}
\label{sec:aggregationOnly}

To isolate the role of aggregation, a comparison should start from A and preserve its constraint functions. Only the order of averaging layer-local routing statistics and applying those functions should change. Define
\begin{equation}
 \bar a_i^s=\frac1L\sum_{\ell=1}^{L}q_{\ell i,a_{\ell i}}^s,
 \qquad
 \bar m_i^v=\frac1L\sum_{\ell=1}^{L}m_{\ell i}^v.
 \label{eq:aggregationStatistics}
\end{equation}
The appearance statistic averages each layer's affinity to its own clean top-1 anchor. It does not average probabilities of equally numbered experts.

The prospective aggregated-statistic control is
\begin{align}
 \mathcal L_s^{\mathrm{agg}}
 &=-\frac1B\sum_i\log\bar a_i^s,\nonumber\\
 \mathcal L_d^{\mathrm{agg}}
 &=\frac1B\sum_i[\rho_d-\bar m_i^d]_+,\label{eq:aggregationRetention}\\
 \mathcal L_o^{\mathrm{agg}}
 &=\frac1B\sum_i[\bar m_i^o-\rho_o]_+.\nonumber
\end{align}
Its ordering term is
\begin{align}
 \mathcal L_{\mathrm{ord}}^{\mathrm{agg}}
 &=\frac1B\sum_i[\bar m_i^d+\gamma_{sd}-\bar m_i^s]_+\nonumber\\
 &\quad+\frac1B\sum_i[\bar m_i^o+\gamma_{do}-\bar m_i^d]_+.
 \label{eq:aggregationOrder}
\end{align}
This control keeps A's negative-log appearance anchor, degradation lower bound, and occlusion upper bound. It does not substitute B's set-mass appearance penalty or squared occlusion target. The complete comparison objective is
\begin{align}
 \mathcal L^{\mathrm{agg}}
 &=\mathcal L_{\mathrm{ce}}^A
  +\lambda_s^A\mathcal L_s^{\mathrm{agg}}
  +\lambda_d^A\mathcal L_d^{\mathrm{agg}}\nonumber\\
 &\quad+\lambda_o^A\mathcal L_o^{\mathrm{agg}}
  +\lambda_{\mathrm{ord}}^A\mathcal L_{\mathrm{ord}}^{\mathrm{agg}}
  +\lambda_b^A\mathcal L_{\mathrm{bal}}^A.
 \label{eq:aggregationObjective}
\end{align}
Classification weighting and layerwise balancing remain exactly those of A. The architecture, residual scale, all coefficients and thresholds, probability safeguard, views and transformation strengths, crop and occlusion rules, source batch size, minibatch order and augmentation draws, training stages and budget, optimizer and learning-rate schedule, paired initialization and seeds, and validation-only checkpoint selection must also remain fixed. The relevant effect is the direct paired difference between A and this control, rather than a comparison of their separate gains against differently configured baselines.

No such aggregation-only experiment is available in the reported results. The historical B tables cannot substitute for it. The proposed design specifies the missing controlled test and makes no claim about its outcome.

\section{Historical Dataset and External-Shift Results}
\label{sec:historicalDatasets}

\subsection{Dataset-Specific Protocols}

Table~\ref{tab:origVII} reports additional recognition and routing observations with $E=8$ and $k=2$. Its CIFAR-100/ViT-B/16 rows use A with unpaired runs and clean-test checkpoint selection. Other datasets and DeiT-Small use the original B configuration with pooled balancing. These observations are separate from the main five-seed, paired, validation-selected A comparison in main Table~\ref{tab:origIV}. In particular, they do not evaluate A's transfer under one unchanged recipe or the corrected B balancing term.

Synthetic perturbations comprise brightness, contrast, Gaussian noise, blur, and occlusion. The highest evaluated severity is S5. Mean S5 averages noise, blur, and occlusion for CIFAR-100 with ViT-B/16; all five types for Tiny-ImageNet and CIFAR-100 with DeiT-Small; and six types, including random erasing, for ImageNet-100. Random erasing also belongs to the ImageNet-100 occlusion group. Tiny-ImageNet and ImageNet-100 share B's losses, crop, residual scale, batch size, and coefficients, but their epoch schedules differ as described above.

ImageNet-C uses 100 classes, 15 corruption types, five severities, and 5,000 images per condition. Its replacement gap compares brightness and contrast with the other 13 types. This differs from the appearance--occlusion gap used for the synthetic suites. All gaps retain their protocol-specific definitions.

ViT-B/16 has higher displayed Mean S5 on Tiny-ImageNet, ImageNet-100, and ImageNet-C. DeiT-Small's Mean S5 decreases from $55.4\%$ to $54.5\%$ despite greater routing separation. This observation under a separate B recipe illustrates why recognition accuracy and routing gaps must be evaluated separately. It does not identify which of B's coupled changes causes the decrease.

  \begin{table*}[!tp]\centering
  \caption{Historical recognition and routing observations under dataset-specific protocols. Accuracy is in percent; routing gaps use unit scale. Mean S5 uses each protocol's corruption set. All models use $E=8$, $k=2$. The CIFAR-100/ViT-B/16 rows are A runs with unpaired, clean-test selection; the remaining rows use original B and its matched control with pooled balancing. They do not evaluate corrected B. Core and replacement gaps are $\mathrm{CDA}_{\mathrm{core}}$ and $\mathrm{CDA}_{\mathrm{repl}}$, except for the ImageNet-C gap marked $\dagger$, which compares the other 13 types with brightness and contrast.}\label{tab:origVII}
  \begingroup\footnotesize\setlength{\tabcolsep}{4pt}\renewcommand{\arraystretch}{1.12}%
  \begin{adjustbox}{max width=\textwidth}\begin{tabular}{@{}llcccc@{}}
\toprule
Dataset / backbone & Method & Clean & Mean S5 & Core gap & Repl. gap \\
\midrule
CIFAR-100 / ViT-B/16 & Matched MV & $85.3 \pm 0.0$ & $46.1 \pm 0.3$ & $0.100 \pm 0.004$ & $0.056 \pm 0.002$ \\
 & Ordered CESE & $86.5 \pm 0.1$ & $48.2 \pm 0.1$ & $0.149 \pm 0.004$ & $0.203 \pm 0.001$ \\
Tiny-ImageNet / ViT-B/16 & Matched MV & $84.6 \pm 0.1$ & $65.2 \pm 0.1$ & $0.050 \pm 0.020$ & $-0.024 \pm 0.018$ \\
 & Ordered CESE & $85.0 \pm 0.2$ & $66.3 \pm 0.0$ & $0.417 \pm 0.024$ & $0.395 \pm 0.023$ \\
ImageNet-100 / ViT-B/16 & Matched MV & $90.1 \pm 0.1$ & $86.0 \pm 0.1$ & $0.004 \pm 0.007$ & $-0.024 \pm 0.004$ \\
 & Ordered CESE & $90.4 \pm 0.1$ & $86.6 \pm 0.1$ & $0.260 \pm 0.093$ & $0.418 \pm 0.065$ \\
ImageNet-C-100$^{\dagger}$ / ViT-B/16 & Matched MV & $90.1 \pm 0.1$ & $57.1 \pm 0.3$ & --- & $0.023 \pm 0.008$ \\
 & Ordered CESE & $90.3 \pm 0.1$ & $58.1 \pm 0.2$ & --- & $0.136 \pm 0.006$ \\
CIFAR-100 / DeiT-Small & Matched MV & $77.8 \pm 2.0$ & $55.4 \pm 2.1$ & $0.125 \pm 0.016$ & $0.073 \pm 0.005$ \\
 & Ordered CESE & $78.0 \pm 2.1$ & $54.5 \pm 2.3$ & $0.157 \pm 0.017$ & $0.137 \pm 0.011$ \\
\bottomrule
\end{tabular}
\end{adjustbox}%
  \endgroup\end{table*}

\subsection{External Distribution Shifts and Diagnostic References}

Table~\ref{tab:origVIII} reports historical B transfer results for overlapping subsets of ImageNet-R [19] (4,730 images, 25 classes), ImageNet-Sketch [20] (5,092 images, 100 classes), and ObjectNet [21] (16,450 images, 92 categories mapped to 100 ImageNet classes). The first two evaluations retain 100 output classes. ObjectNet uses a separately aligned ImageNet-100 training split. A top prediction must belong to the valid ImageNet label set; mapped probabilities are not summed.

These sets do not supply paired clean instances. For routing diagnostics, ImageNet-R and ImageNet-Sketch cycle through sorted, same-class clean validation references. ObjectNet selects the $k$ most frequent experts on clean validation images of the mapped classes for each checkpoint, category, and layer. Labels identify diagnostic references only; recognition requires neither reference images nor reference labels. Soft replacement is one minus reference probability mass.

The initialization checkpoint precedes further training, and Matched MV controls that further training within the original protocol. Ordered CESE exceeds Matched MV by $2.2$, $1.9$, and $1.6$ percentage points on ImageNet-R, ImageNet-Sketch, and the ObjectNet overlap, respectively, and exceeds initialization on all three. Reference mass rises on ImageNet-R and ObjectNet but falls on ImageNet-Sketch. Thus the observed recognition gains accompany different retention trends. These results evaluate historical B with pooled balancing, not main A or corrected B.

  \begin{table*}[!tp]\centering
  \caption{Historical external-shift evaluation using original B with pooled balancing. Values are the reported means and sample standard deviations. Accuracy requires no clean reference or reference label; reference mass uses the class-based diagnostic construction in Section~\ref{sec:historicalDatasets}. ObjectNet uses the separately aligned training split. The initialization, Matched MV, and Ordered CESE rows retain their original protocol and do not evaluate the balancing correction.}\label{tab:origVIII}
  \begingroup\footnotesize\setlength{\tabcolsep}{4pt}\renewcommand{\arraystretch}{1.12}%
  \begin{adjustbox}{max width=\textwidth}\begin{tabular}{@{}llcc@{}}
\toprule
Evaluation set & Method & Accuracy (\%) & Reference mass \\
\midrule
ImageNet-R (25 classes; 4,730 images) & Initialization checkpoint & $45.8 \pm 0.4$ & $0.707 \pm 0.063$ \\
 & Matched MV & $44.9 \pm 0.8$ & $0.659 \pm 0.053$ \\
 & Ordered CESE & $47.1 \pm 0.5$ & $0.690 \pm 0.030$ \\
ImageNet-Sketch (100 classes; 5,092 images) & Initialization checkpoint & $36.4 \pm 0.8$ & $0.739 \pm 0.051$ \\
 & Matched MV & $35.6 \pm 0.1$ & $0.687 \pm 0.042$ \\
 & Ordered CESE & $37.5 \pm 0.4$ & $0.625 \pm 0.032$ \\
ObjectNet overlap (92 categories; 16,450 images) & Initialization checkpoint & $48.9 \pm 0.5$ & $0.681 \pm 0.084$ \\
 & Matched MV & $48.4 \pm 0.1$ & $0.643 \pm 0.039$ \\
 & Ordered CESE & $50.0 \pm 0.3$ & $0.708 \pm 0.020$ \\
\bottomrule
\end{tabular}
\end{adjustbox}%
  \endgroup\end{table*}

\subsection{Follow-up A/B Records under an Adjusted Protocol}

Table~\ref{tab:origXXVI} preserves the follow-up A/B comparison. Each interval compares exposed S5 with its own formulation-specific MV objective. Full A and original B each improve the displayed CIFAR-100 exposed-S5 mean against their own control, whereas neither Tiny-ImageNet interval establishes a gain. No direct paired A-versus-B interval is supplied.

Retention functions, classification, balancing, and training settings differ. These results therefore neither rank A and B nor isolate cross-layer aggregation. The B and MV-B rows remain historical records associated with the original pooled-balancing definition. The adjusted follow-up protocol and its documentation limits are discussed in Section~\ref{sec:followup}; these results are separate from the earlier dataset table.

  \begin{table*}[!tp]\centering
  \caption{Follow-up records for main CESE-A and historical CESE-B under the adjusted protocol. Every B and MV-B row refers to the original pooled-balancing objective; corrected B is not evaluated. Each reported interval compares exposed S5 with the corresponding MV-A or MV-B objective. Accuracy is in percent and differences are percentage points. Multiple objectives change, and no direct paired A-versus-B interval or aggregation-only comparison is supplied.}\label{tab:origXXVI}
  \begingroup\footnotesize\setlength{\tabcolsep}{4pt}\renewcommand{\arraystretch}{1.12}%
  \begin{adjustbox}{max width=\textwidth}\begin{tabular}{@{}llcccc@{}}
\toprule
Dataset & Method & Clean & Exposed S5 & Held-out S5 & $\Delta$ within formulation [95\% CI] \\
\midrule
CIFAR-100 & MV-A & $85.00$ & $56.00$ & $49.50$ & --- \\
CIFAR-100 & CESE-A & $85.50$ & $57.00$ & $49.90$ & $+1.00 [0.75, 1.25]$ \\
CIFAR-100 & MV-B & $85.00$ & $56.00$ & $49.50$ & --- \\
CIFAR-100 & CESE-B & $85.35$ & $56.90$ & $49.75$ & $+0.90 [0.65, 1.15]$ \\
Tiny-ImageNet & MV-A & $66.00$ & $35.00$ & $29.00$ & --- \\
Tiny-ImageNet & CESE-A & $66.00$ & $34.70$ & $28.95$ & $-0.30 [-1.03, 0.43]$ \\
Tiny-ImageNet & MV-B & $66.00$ & $35.00$ & $29.00$ & --- \\
Tiny-ImageNet & CESE-B & $66.15$ & $35.30$ & $29.15$ & $+0.30 [-0.16, 0.76]$ \\
\bottomrule
\end{tabular}
\end{adjustbox}%
  \endgroup\end{table*}

\section{Additional A Evaluations, Adaptation References, and Routing Controls}
\label{sec:additionalControls}

\subsection{CIFAR-100-C under the Earlier Dataset Comparison Protocol}

Table~\ref{tab:origXIV} uses clean-test checkpoint selection and summarizes unpaired CIFAR-100 runs. Ordered CESE reaches $72.87\%$ over all 95 corruption conditions, compared with $71.99\%$ for Matched MV. At severity 5 the means are $64.15\%$ and $62.99\%$. The displayed gains are $0.88$ and $1.16$ percentage points.

The means are higher for both the seven families resembling training perturbations and the other 12 types. The seven families are Gaussian noise, defocus blur, glass blur, motion blur, zoom blur, brightness, and contrast. The other-corruptions group is a test grouping, not a controlled exclusion from every model training stage. Main Table~\ref{tab:origIV} reports the separate paired validation protocol, with gains of $0.96$ points over all conditions and $1.06$ points at severity 5. These two protocols are not pooled.

  \begin{table*}[!tp]\centering
  \caption{CIFAR-100-C under the earlier dataset comparison protocol with unpaired runs and clean-test selection. The first row averages all 95 conditions; the other rows use severity 5. Related families comprise Gaussian noise, defocus, glass, motion and zoom blur, brightness, and contrast. The other group contains 12 types and does not establish training exclusion. Main Table~\ref{tab:origIV} reports the separate paired validation protocol.}\label{tab:origXIV}
  \begingroup\footnotesize\setlength{\tabcolsep}{4pt}\renewcommand{\arraystretch}{1.12}%
  \begin{adjustbox}{max width=\textwidth}\begin{tabular}{@{}lcc@{}}
\toprule
Evaluation & Matched MV & Ordered CESE \\
\midrule
All severities & $71.99 \pm 0.11$ & $72.87 \pm 0.23$ \\
All types, S5 & $62.99 \pm 0.19$ & $64.15 \pm 0.30$ \\
Related families, S5 & $64.52 \pm 0.16$ & $65.60 \pm 0.33$ \\
Other corruptions, S5 & $62.10 \pm 0.22$ & $63.30 \pm 0.28$ \\
\bottomrule
\end{tabular}
\end{adjustbox}%
  \endgroup\end{table*}

\subsection{Adaptation References under Unmatched Protocols}

Table~\ref{tab:origV} reports trainable capacity and accuracy for adaptation references, including classification heads. LoRA with rank 8 [12] modifies fused query, key, and value projections in the last four blocks. Dense adapters follow those blocks with bottleneck dimensions 64 or 512; Adapter-512 has trainable capacity close to the sparse model.

Linear probing uses clean images, whereas LoRA and dense adapters use four views. These models train from the pretrained backbone for two epochs, with batch size 64 and two-step accumulation. The sparse rows instead use initialization followed by further training, different preprocessing, unpaired runs, and clean-test selection. Their $6.8$-point Mean S5 difference from Adapter-512 cannot establish a routing-regularization effect or a fair adaptation ranking. A matched Adapter-512 comparison would need the same stages, budget, views, preprocessing, and validation selection; it is not reported. Main Table~\ref{tab:origIV} evaluates the added routing penalties within matched sparse adapters.

  \begin{table*}[!tp]\centering
  \caption{Adaptation capacity and accuracy under unmatched CIFAR-100 protocols. Parameter counts include the head and are in millions; MV denotes multiview classification. Sparse rows use initialization plus further training, unpaired runs, and clean-test selection. LoRA and dense adapters use the separate two-epoch procedure described here. These reference results do not establish a fair adaptation ranking or a training-cost advantage.}\label{tab:origV}
  \begingroup\footnotesize\setlength{\tabcolsep}{4pt}\renewcommand{\arraystretch}{1.12}%
  \begin{adjustbox}{max width=\textwidth}\begin{tabular}{@{}lccc@{}}
\toprule
Method & Trainable parameters & Clean & Mean S5 \\
\midrule
Linear probe & 0.077M & $73.2 \pm 0.1$ & $22.6 \pm 0.1$ \\
LoRA-r8 MV & 0.175M & $78.2 \pm 0.6$ & $35.0 \pm 0.6$ \\
Adapter-64 MV & 0.480M & $78.4 \pm 0.4$ & $34.9 \pm 0.2$ \\
Adapter-512 MV & 3.234M & $83.0 \pm 0.2$ & $41.4 \pm 0.1$ \\
Sparse MoE + matched MV & 3.27M & $85.3 \pm 0.0$ & $46.1 \pm 0.3$ \\
Sparse MoE + Ordered CESE & 3.27M & $86.5 \pm 0.1$ & $48.2 \pm 0.1$ \\
\bottomrule
\end{tabular}
\end{adjustbox}%
  \endgroup\end{table*}

\subsection{Auxiliary Routing Controls}

Table~\ref{tab:origXV} compares routing configurations with a frozen ViT-B/16, eight experts per adapter, and two active experts. Fixed Top-$k$ denotes learned routing with a fixed expert budget, not fixed expert identities. The paired checkpoint trains on one clean and one corrupted view with classification and balancing. The multiview control uses four views. Ordered CESE adds the conditional routing losses.

The entropy baseline encourages higher normalized router entropy. Appearance retention with balancing keeps the appearance penalty and removes degradation, occlusion, and ordering terms. Unordered targets retain the three retention penalties with $\rho_d=0.40$ and $\rho_o=0.35$ but remove the explicit ordering term. The category bounds remain and continue to imply constraints. The high-threshold configuration sets both thresholds to $0.75$; its occlusion hinge is still an upper bound, so it permits different mass across categories.

These auxiliary configurations retain the same inference budget but use distinct training settings. The retention and target baselines use A, with source batch size 128 for seed 0 and 64 for seeds 1 and 2. They set $\lambda_s=0.02$ and $\lambda_b=0.05$. Target variants also set $\lambda_d=0.005$ and $\lambda_o=0.01$, with zero ordering weight. The historical entropy control averages classification equally over four views and uses pooled-balancing weight $0.005$, entropy weight $0.02$, residual scale $1.0$, batch size 64, and two-step gradient accumulation. Its pooled-balancing definition is retained to identify the original experiment, not replaced retrospectively by the correction in Section~\ref{sec:Bcorrection}. All four auxiliary controls train for two epochs at learning rate $10^{-4}$.

Mean S5 rises from $24.7\%$ for Fixed Top-$k$ to $43.2\%$ for paired training and $46.1\%$ for matched multiview training. Ordered CESE reaches $48.2\%$, adding $2.1$ points to that multiview control. Its core and replacement gaps are $0.149$ and $0.203$, the largest in the listed configurations. These means describe distinct training settings; they do not isolate the effect of each changed component. Main Table~\ref{tab:origIV} supplies the common-protocol comparison.

  \begin{table*}[!tp]\centering
  \caption{Auxiliary routing controls on synthetic CIFAR-100 corruptions. All configurations use $E=8$ and $k=2$. Accuracy is in percent; routing gaps use unit scale at S5. The text specifies each distinct training configuration. The entropy control retains its original pooled-balancing protocol. These rows are descriptive references rather than a fully matched method ranking.}\label{tab:origXV}
  \begingroup\footnotesize\setlength{\tabcolsep}{4pt}\renewcommand{\arraystretch}{1.12}%
  \begin{adjustbox}{max width=\textwidth}\begin{tabular}{@{}lcccc@{}}
\toprule
Configuration & Clean & Mean S5 & Core gap & Repl. gap \\
\midrule
Fixed Top-$k$ & $83.7 \pm 0.6$ & $24.7 \pm 0.3$ & $0.100 \pm 0.005$ & $0.019 \pm 0.004$ \\
Paired Fixed Top-$k$ & $84.7 \pm 0.4$ & $43.2 \pm 0.2$ & $0.073 \pm 0.004$ & $0.040 \pm 0.003$ \\
Matched multiview control & $85.3 \pm 0.0$ & $46.1 \pm 0.3$ & $0.100 \pm 0.004$ & $0.056 \pm 0.002$ \\
Router entropy & $84.5 \pm 0.0$ & $42.2 \pm 0.1$ & $0.071 \pm 0.004$ & $0.056 \pm 0.006$ \\
Appearance retention + balancing & $85.7 \pm 0.1$ & $45.9 \pm 0.0$ & $0.108 \pm 0.004$ & $0.062 \pm 0.003$ \\
Unordered targets & $85.7 \pm 0.1$ & $46.0 \pm 0.2$ & $0.110 \pm 0.006$ & $0.068 \pm 0.006$ \\
Unordered targets, high threshold & $85.7 \pm 0.1$ & $45.9 \pm 0.0$ & $0.109 \pm 0.005$ & $0.062 \pm 0.003$ \\
Ordered CESE & $86.5 \pm 0.1$ & $48.2 \pm 0.1$ & $0.149 \pm 0.004$ & $0.203 \pm 0.001$ \\
\bottomrule
\end{tabular}
\end{adjustbox}%
  \endgroup\end{table*}

\begin{figure*}[!tp]
 \centering
 \includegraphics[width=0.80\textwidth]{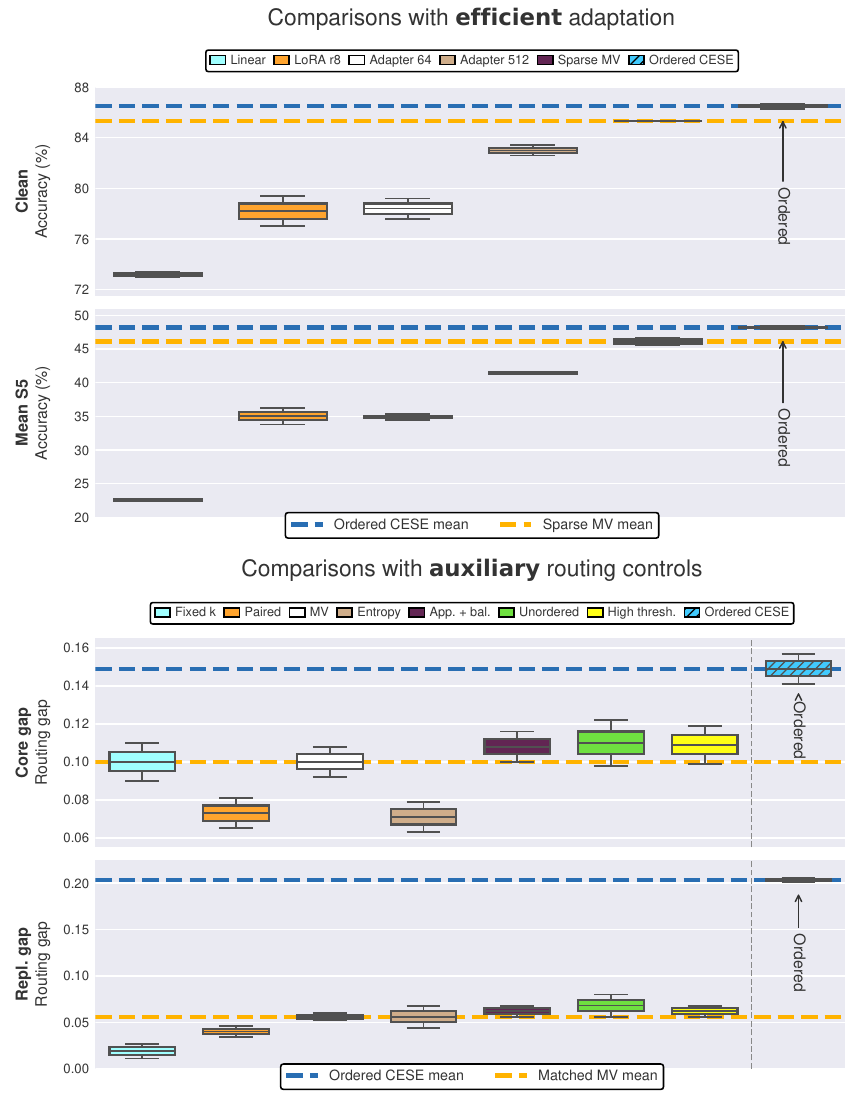}
 \caption{Adaptation and auxiliary routing references on CIFAR-100. Top rows show clean and Mean S5 accuracy from Table~\ref{tab:origV}; bottom rows show core and replacement gaps from Table~\ref{tab:origXV}, in unit scale. Training stages, preprocessing, and selection differ across the adaptation protocols, precluding a fair adaptation ranking or training-cost claim. Boxes span mean $\pm$ sample SD, center lines mark means, and capped whiskers extend to mean $\pm2$ SD; these are descriptive ranges, not confidence intervals. Blue dashed lines mark Ordered CESE means. Orange lines mark Sparse MV means above and Matched MV means below. The artwork retains the original plotted values.}
 \label{fig:original8}
\end{figure*}

\section{Separate Component and Sensitivity Studies}
\label{sec:separateSensitivity}

\subsection{Component Ablation under a Separate Layerwise Configuration}

This study uses three runs of A with two training epochs, source batch size 128, residual scale $0.1$, and learning rate $10^{-4}$. Its loss coefficients are
\begin{equation}
 (\lambda_s,\lambda_d,\lambda_o,\lambda_{\mathrm{ord}},\lambda_b)
 =(0.02,0.005,0.01,0.03,0.05).
 \label{eq:auxWeights}
\end{equation}
The thresholds are $\rho_d=0.30$ and $\rho_o=0.35$, and both ordering margins are $0.05$. Batch size, degradation threshold, and ordering weight differ from the primary CIFAR-100 configuration. The full and reduced objectives in Table~\ref{tab:origXVI} share this separate setup.

Each removal sets the named loss coefficient to zero. Appearance retention only sets $\lambda_d$, $\lambda_o$, and $\lambda_{\mathrm{ord}}$ to zero. Classification and balancing remain active in every row. Removing the occlusion loss retains the occlusion view in classification and, when enabled, in ordering.

The full objective has the highest displayed mean recognition accuracy in this component study. Removing ordering lowers Mean S5 from $46.8\%$ to $46.2\%$. Removing degradation retention or the occlusion upper bound gives $46.3\%$ and $46.1\%$, respectively; appearance retention alone reaches $46.2\%$. Routing separation remains positive after these removals. For example, the replacement gap changes from $0.103$ to $0.099$ without ordering. The appearance--occlusion gap therefore reflects contributions from multiple terms and does not measure the complete ordering through degradation.

  \begin{table*}[!tp]\centering
  \caption{Component ablation under the separate layerwise configuration in Section~\ref{sec:separateSensitivity}. All configurations retain classification and balancing, and all four views. Appearance retention only refers to the conditional routing terms. Accuracy is in percent; routing gaps use S5. The setup differs from the primary component controls in main Table~\ref{tab:origXI}.}\label{tab:origXVI}
  \begingroup\footnotesize\setlength{\tabcolsep}{4pt}\renewcommand{\arraystretch}{1.12}%
  \begin{adjustbox}{max width=\textwidth}\begin{tabular}{@{}lccccc@{}}
\toprule
Conditional objective & Clean & Mean S5 & Noise S5 & Core gap & Repl. gap \\
\midrule
Full Ordered CESE & $86.5 \pm 0.1$ & $46.8 \pm 0.1$ & $32.9 \pm 0.1$ & $0.129 \pm 0.004$ & $0.103 \pm 0.001$ \\
Without ordering & $86.0 \pm 0.1$ & $46.2 \pm 0.2$ & $32.5 \pm 0.2$ & $0.120 \pm 0.005$ & $0.099 \pm 0.006$ \\
Without degradation retention & $85.8 \pm 0.0$ & $46.3 \pm 0.2$ & $32.3 \pm 0.3$ & $0.122 \pm 0.007$ & $0.098 \pm 0.008$ \\
Without occlusion upper bound & $85.9 \pm 0.0$ & $46.1 \pm 0.2$ & $32.3 \pm 0.2$ & $0.125 \pm 0.007$ & $0.099 \pm 0.008$ \\
Appearance retention only & $85.9 \pm 0.1$ & $46.2 \pm 0.2$ & $32.4 \pm 0.3$ & $0.122 \pm 0.004$ & $0.092 \pm 0.005$ \\
\bottomrule
\end{tabular}
\end{adjustbox}%
  \endgroup\end{table*}

\subsection{Threshold and Margin Sensitivity}

Table~\ref{tab:origXVII} evaluates five settings with seed 0. The experiment uses A, batch size 128, two epochs, $\rho_d=0.40$, and $\lambda_{\mathrm{ord}}=0.03$; the other coefficients follow Eq.~\eqref{eq:auxWeights}. We vary the occlusion upper bound $\rho_o$ or the common margin $\gamma_{sd}=\gamma_{do}=\gamma$, keeping the other fixed.

Mean S5 ranges from $46.8\%$ to $47.0\%$, while clean accuracy ranges from $85.8\%$ to $86.5\%$. A larger $\rho_o$ relaxes the upper bound on occlusion reference mass. The resulting routing gap also depends on classification and the other routing losses, so its response is not monotonic. The reference setting gives the highest clean accuracy, and $\gamma=0.10$ gives the highest displayed Mean S5. These settings describe local sensitivity for one seed; they do not establish a generally optimal threshold or margin.

  \begin{table*}[!tp]\centering
  \caption{Threshold and margin sensitivity with seed 0 under the separate A configuration. The reference is $(\rho_o,\gamma)=(0.35,0.05)$. Each setting changes either $\rho_o$ or the common margin $\gamma$. Accuracy is in percent; routing gaps use severity 5. The other settings remain fixed within this study.}\label{tab:origXVII}
  \begingroup\footnotesize\setlength{\tabcolsep}{4pt}\renewcommand{\arraystretch}{1.12}%
  \begin{adjustbox}{max width=\textwidth}\begin{tabular}{@{}lccccc@{}}
\toprule
$\rho_o$ & $\gamma_{sd}=\gamma_{do}$ & Clean & Mean S5 & Core gap & Repl. gap \\
\midrule
$0.350$ & $0.050$ & $86.5$ & $46.8$ & $0.129$ & $0.103$ \\
$0.500$ & $0.050$ & $85.9$ & $46.9$ & $0.186$ & $0.155$ \\
$0.650$ & $0.050$ & $85.8$ & $46.8$ & $0.175$ & $0.150$ \\
$0.350$ & $0.100$ & $85.9$ & $47.0$ & $0.195$ & $0.165$ \\
$0.350$ & $0.150$ & $85.8$ & $46.9$ & $0.200$ & $0.170$ \\
\bottomrule
\end{tabular}
\end{adjustbox}%
  \endgroup\end{table*}

\subsection{Inference Expert-Budget Sensitivity}

Table~\ref{tab:origXVIII} changes inference $k$ to 1, 2, 3, or 4 using checkpoints trained with $E=8$ and $k=2$. Model parameters and residual scales remain fixed. Aggregation weights are normalized over the selected set as in main Eq.~\eqref{eq:prob}, so changing $k$ changes both the participating experts and their weights.

Ordered CESE has higher displayed Mean S5 than its control at all four inference budgets, with gains ranging from $0.76$ to $2.10$ percentage points. Its highest Mean S5 is $48.2\%$ at $k=2$, the training budget; the means at $k=1,3,4$ are $46.62\%$, $46.84\%$, and $46.30\%$, respectively. This sweep evaluates fixed models under changed inference rules. Main Table~\ref{tab:origXIII} instead retrains every tested expert-pool and active-expert configuration with paired initialization and validation selection.

  \begin{table*}[!tp]\centering
  \caption{Inference-$k$ sensitivity on CIFAR-100. Every checkpoint was trained with $E=8$, $k=2$ and remains fixed throughout this sweep. Accuracy is in percent. $\Delta$ Mean S5 is the difference between the displayed method means. This experiment is separate from the paired retraining study in main Table~\ref{tab:origXIII}.}\label{tab:origXVIII}
  \begingroup\footnotesize\setlength{\tabcolsep}{4pt}\renewcommand{\arraystretch}{1.12}%
  \begin{adjustbox}{max width=\textwidth}\begin{tabular}{@{}lccccc@{}}
\toprule
Inference $k$ & Control clean & Ordered clean & Control Mean S5 & Ordered Mean S5 & $\Delta$ Mean S5 \\
\midrule
$1$ & $84.77 \pm 0.20$ & $84.95 \pm 0.16$ & $45.69 \pm 0.34$ & $46.62 \pm 0.36$ & $+0.93$ \\
$2$ & $85.3 \pm 0.0$ & $86.5 \pm 0.1$ & $46.1 \pm 0.3$ & $48.2 \pm 0.1$ & $+2.10$ \\
$3$ & $85.37 \pm 0.05$ & $85.42 \pm 0.14$ & $45.89 \pm 0.41$ & $46.84 \pm 0.48$ & $+0.95$ \\
$4$ & $85.19 \pm 0.09$ & $85.35 \pm 0.20$ & $45.54 \pm 0.38$ & $46.30 \pm 0.52$ & $+0.76$ \\
\bottomrule
\end{tabular}
\end{adjustbox}%
  \endgroup\end{table*}

\section{Matched Consistency Controls and Routing Diagnostics}
\label{sec:matchedConsistency}

\subsection{Shared Protocol and Fixed Objectives}

This comparison uses A and common seeds $\{0,1,2\}$. All models share a frozen ViT-B/16, four adapted blocks, eight experts, two active experts, bottleneck dimension 64, and residual scale $0.1$. Each branch starts from its seed's initialization selected by validation accuracy. Further training uses two epochs, source batch size 8, AdamW at $10^{-4}$, and weight decay $0.05$. Transformations are shared across methods. Every objective retains $\mathcal L_{\mathrm{ce}}^A+0.05\mathcal L_{\mathrm{bal}}^A$. These settings distinguish this comparison from the auxiliary protocols in Tables~\ref{tab:origXV} and~\ref{tab:origV}.

Uniform router KL applies the same rule to appearance, degradation, and occlusion:
\begin{equation}
 \mathcal L_{\mathrm{UKL}}=
 \frac1{3LB}\sum_{\ell,i}\sum_{v\in\{s,d,o\}}
 D_{\mathrm{KL}}\!\left(\operatorname{sg}(\mathbf q_{\ell i}^{c})
 \mathbin\Vert\mathbf q_{\ell i}^{v}\right).
 \label{eq:UKL}
\end{equation}
Here $\mathbf q$ is the full softmax over experts. The clean distribution is detached in this consistency term, but still receives classification and balancing gradients. The coefficient is $0.05$. Uniform means that the same rule is used across categories, not that every image has a uniform expert distribution.

Prediction JS constrains the four class distributions. Let $\mathbf p_i^v$ denote the prediction for view $v$ and $\bar{\mathbf p}_i=\frac14\sum_{v\in\mathcal V}\mathbf p_i^v$. Its loss is
\begin{equation}
 \mathcal L_{\mathrm{PJS}}=
 \frac1{4B}\sum_i\sum_{v\in\mathcal V}
 D_{\mathrm{KL}}(\mathbf p_i^v\mathbin\Vert\bar{\mathbf p}_i).
 \label{eq:PJS}
\end{equation}
Its coefficient and softmax temperature are both $1.0$. All four branches and their mixture remain differentiable. This control uses the four current transformations and does not include full AugMix augmentation-chain mixing [2].

Main Section~\ref{sec:controls} defines the PRC regularizer port in Eq.~\eqref{eq:prc}. It averages three clean--perturbed view pairs and four layers with weight $0.005$. Correlations use the physical batch of eight source images without centering or standardization, with gradients through both views. Classification and balancing remain active. Batch-estimate stability and loss/router-gradient scales are unverified; equal-budget validation tuning is unreported. The fixed weights do not establish comparative performance after equal-budget tuning or a reproduction of each full method.

Component ablations retain all four views and remove only the named term. Appearance-only retention removes degradation, occlusion, and ordering terms. Removing the occlusion loss keeps its view in classification and any retained ordering loss. Removing explicit ordering retains the category bounds; when $\rho_d=0.40$ and $\rho_o=0.35$ are satisfied, they already imply a degradation--occlusion margin of $0.05$. This ablation tests the explicit penalty, not removal of the complete category prior.

\subsection{Test Recognition and Routing}

All synthetic diagnostics evaluate the 10,000 official test source images at severities 1 to 5, with shared operators, preprocessing, and evaluation seed. Reference mass and overlap average images and layers with equal operator weights within each category. Ordering tests first average category masses across layers for each image; joint margin requires both $0.05$ margins. The stricter event requiring every operator pair and every layer to satisfy both margins has zero frequency for all seven methods at S5. Accordingly, the reported joint statistic does not establish layer-by-layer satisfaction.

Tables~\ref{tab:origXIX} and~\ref{tab:origXX} report category responses and displayed-mean differences. The full objective has greater appearance--occlusion separation than the consistency and reduced-objective controls. Table~\ref{tab:origXXI} adds official CIFAR-100-C S5 recognition to main Table~\ref{tab:origXI}. These three-seed means, sample SDs, and displayed differences compare fixed-weight implementations. Primary five-seed paired intervals appear separately in main Tables~\ref{tab:origIV} and~\ref{tab:origVI}.

  \begin{table*}[!tp]\centering
  \caption{Test routing at S5 under matched training and validation selection. Values are mean $\pm$ sample SD across seeds 0 to 2 and use unit scale. Gaps are appearance minus occlusion. Joint margin requires both $0.05$ margins after category masses are averaged across layers for each image. PRC denotes the regularizer port with matched adapters.}\label{tab:origXIX}
  \begingroup\footnotesize\setlength{\tabcolsep}{4pt}\renewcommand{\arraystretch}{1.12}%
  \begin{adjustbox}{max width=\textwidth}\begin{tabular}{@{}lccccc@{}}
\toprule
Method & Appearance mass & Mass gap & Appearance overlap & Overlap gap & Joint margin \\
\midrule
Matched MV & $0.4379 \pm 0.0296$ & $-0.0250 \pm 0.0087$ & $0.6677 \pm 0.0134$ & $0.0346 \pm 0.0171$ & $0.0021 \pm 0.0011$ \\
PRC port & $0.4401 \pm 0.0297$ & $-0.0280 \pm 0.0099$ & $0.6743 \pm 0.0071$ & $0.0280 \pm 0.0062$ & $0.0017 \pm 0.0015$ \\
Uniform router KL & $0.4343 \pm 0.0332$ & $-0.0263 \pm 0.0075$ & $0.6905 \pm 0.0219$ & $0.0133 \pm 0.0088$ & $0.0011 \pm 0.0007$ \\
Prediction JS (four views) & $0.4384 \pm 0.0274$ & $-0.0305 \pm 0.0069$ & $0.6640 \pm 0.0088$ & $0.0225 \pm 0.0096$ & $0.0014 \pm 0.0010$ \\
Without ordering & $0.4915 \pm 0.0278$ & $0.0088 \pm 0.0152$ & $0.7051 \pm 0.0147$ & $0.0643 \pm 0.0086$ & $0.0058 \pm 0.0051$ \\
Appearance retention only & $0.4935 \pm 0.0264$ & $0.0052 \pm 0.0114$ & $0.6995 \pm 0.0024$ & $0.0629 \pm 0.0056$ & $0.0043 \pm 0.0025$ \\
Ordered CESE & $0.5601 \pm 0.0306$ & $0.2044 \pm 0.0200$ & $0.7480 \pm 0.0198$ & $0.1376 \pm 0.0123$ & $0.4140 \pm 0.0102$ \\
\bottomrule
\end{tabular}
\end{adjustbox}%
  \endgroup\end{table*}

  \begin{table*}[!tp]\centering
  \caption{Ordered CESE minus each comparator on common seeds 0 to 2. $\Delta_{\mathrm{disp}}$ is the difference between displayed means. Accuracy differences are percentage points; routing differences are S5 gaps on unit scale. Dashes mark endpoints not evaluated. These contrasts are not the five-seed paired intervals of the primary comparison.}\label{tab:origXX}
  \begingroup\footnotesize\setlength{\tabcolsep}{4pt}\renewcommand{\arraystretch}{1.12}%
  \begin{adjustbox}{max width=\textwidth}\begin{tabular}{@{}lccc@{}}
\toprule
Comparator & C19 all95 $\Delta_{\rm disp}$ (pp) & Mass gap $\Delta_{\rm disp}$ & Overlap gap $\Delta_{\rm disp}$ \\
\midrule
Matched MV & $+0.97$ & $+0.2294$ & $+0.1030$ \\
PRC port & $+1.00$ & $+0.2324$ & $+0.1096$ \\
Uniform router KL & $+0.94$ & $+0.2307$ & $+0.1243$ \\
Prediction JS (four views) & $+0.68$ & $+0.2349$ & $+0.1151$ \\
Without ordering & --- & $+0.1956$ & $+0.0733$ \\
Appearance retention only & --- & $+0.1992$ & $+0.0747$ \\
\bottomrule
\end{tabular}
\end{adjustbox}%
  \endgroup\end{table*}

  \begin{table*}[!tp]\centering
  \caption{Additional recognition results at severity 5 on seeds 0 to 2. C19 S5 is mean $\pm$ sample SD in percent. $\Delta_{\mathrm{disp}}$ is Ordered CESE minus the displayed comparator mean in percentage points. Dashes mark endpoints not evaluated. All comparisons retain the fixed-weight and tuning qualifications of Section~\ref{sec:matchedConsistency}.}\label{tab:origXXI}
  \begingroup\footnotesize\setlength{\tabcolsep}{4pt}\renewcommand{\arraystretch}{1.12}%
  \begin{adjustbox}{max width=\textwidth}\begin{tabular}{@{}lccc@{}}
\toprule
Method & C19 S5 & $\Delta_{\rm disp}$ 3-op S5 & $\Delta_{\rm disp}$ C19 S5 \\
\midrule
Matched MV & $62.54 \pm 0.28$ & $+1.49$ & $+1.07$ \\
PRC port & $62.49 \pm 0.20$ & $+1.58$ & $+1.12$ \\
Uniform router KL & $62.57 \pm 0.23$ & $+1.54$ & $+1.04$ \\
Prediction JS (four views) & $62.94 \pm 0.10$ & $+0.86$ & $+0.67$ \\
Without ordering & --- & $+1.41$ & --- \\
Appearance retention only & --- & $+1.33$ & --- \\
Ordered CESE & $63.61 \pm 0.14$ & --- & --- \\
\bottomrule
\end{tabular}
\end{adjustbox}%
  \endgroup\end{table*}

\section{Offline Probes of Perturbation Information in Routing}
\label{sec:offlineProbes}

\subsection{Disjoint-Source Probe Protocol}

Probes fit on 5,000 held-out CIFAR-100 training images and evaluate on 10,000 official test images. All views of an image stay with their source, and standardization uses only fitting data. Confidence features are maximum class probability, the margin between the two largest class probabilities, and predictive entropy. Routing features are layerwise clean-reference mass, hard overlap, and router entropy. We test each feature set and their combination.

Group and failure prediction use logistic regression with $C=1$ and at most 1,000 iterations. Severity prediction uses ridge regression with $\alpha=1$. The in-distribution (ID) protocol reuses corruption types for fitting and evaluation. Leave-one-corruption-out (LOCO) fits on four types and tests on the fifth, excluding that type only from probe fitting. The recognition models remain unchanged. LOCO therefore tests severity transfer of probe features, not classification after excluding an operator from recognition-model training. The paired clean references make these probes offline diagnostics.

\subsection{Probe Results and Limits}

Within Ordered CESE, routing features improve group balanced accuracy and familiar-type severity $R^2$ over confidence features; joint features further improve ID $R^2$ (Table~\ref{tab:origX}). Matched MV has higher routing-based group accuracy than Ordered CESE, whereas Ordered CESE has higher familiar-type severity $R^2$. Routing and joint LOCO $R^2$ values are negative in both models, compared with small positive values for confidence features. Confidence also gives better failure AUROC, with no gain from the joint features. These results do not show improved failure detection or severity transfer from routing features.

  \begin{table*}[!tp]\centering
  \caption{Offline probes fitted and evaluated on disjoint source images. Values are mean $\pm$ sample SD across five training seeds. Group balanced accuracy is in percent; other metrics use unit scale. ID uses the same corruption types for fitting and evaluation. LOCO evaluates severity prediction on a corruption type excluded only from probe fitting; recognition models are unchanged. Routing features require paired clean references.}\label{tab:origX}
  \begingroup\footnotesize\setlength{\tabcolsep}{4pt}\renewcommand{\arraystretch}{1.12}%
  \begin{adjustbox}{max width=\textwidth}\begin{tabular}{@{}llcccc@{}}
\toprule
Model & Features & Group bal. acc. & Severity $R^2$ ID & Severity $R^2$ LOCO & Failure AUROC \\
\midrule
Matched MV & Confidence & $48.37 \pm 0.24$ & $0.102 \pm 0.002$ & $0.062 \pm 0.004$ & $0.895 \pm 0.001$ \\
 & Routing & $63.31 \pm 3.40$ & $0.188 \pm 0.026$ & $-0.546 \pm 0.470$ & $0.734 \pm 0.006$ \\
 & Joint & $63.51 \pm 3.31$ & $0.208 \pm 0.022$ & $-0.520 \pm 0.464$ & $0.894 \pm 0.001$ \\
Ordered CESE & Confidence & $48.24 \pm 0.22$ & $0.104 \pm 0.002$ & $0.065 \pm 0.002$ & $0.895 \pm 0.001$ \\
 & Routing & $57.42 \pm 2.51$ & $0.208 \pm 0.029$ & $-0.168 \pm 0.130$ & $0.734 \pm 0.005$ \\
 & Joint & $58.41 \pm 2.28$ & $0.219 \pm 0.029$ & $-0.170 \pm 0.130$ & $0.894 \pm 0.001$ \\
\bottomrule
\end{tabular}
\end{adjustbox}%
  \endgroup\end{table*}

\section{Follow-up Order, Dataset, and Sensitivity Experiments}
\label{sec:followup}

\subsection{Protocol and Evidence Status}

These additional results use an adjusted protocol and are separate from the primary paired comparison and earlier auxiliary studies. The exposed-S5 endpoint is the follow-up aggregate of perturbations used in training. Held-out S5 gives equal weight to contrast and Gaussian noise at severity 5. Their strengths and the executed training adjustments are not specified in the supplied result records. The prospective configuration is a design specification, not an execution record. The records also do not document every operator-exclusion stage. Consequently, the follow-up endpoints are not substituted for the primary three-operator S5 endpoint.

Tables~\ref{tab:origXII} and~\ref{tab:origXXII}--\ref{tab:origXXV} preserve the supplied point estimates and intervals. Five CIFAR-100 seed observations reproduce exposed and held-out paired Student-$t$ 95\% intervals of $[0.7517,1.2483]$ and $[-0.5114,1.3114]$, consistent with the displayed $[0.75,1.25]$ and $[-0.51,1.31]$. This check concerns the full CESE-A comparison only; the other intervals remain as reported. Image count, severity, and reuse of a baseline do not increase the number of independent training-seed replicates.

\subsection{Fixed Orders and Component Interpretation}

Table~\ref{tab:origXII} compares six fixed orders. Both $s>d>o$ and the reverse $o>d>s$ improve exposed S5 over MV, by $0.80$ and $0.60$ percentage points, with positive reported intervals. The largest displayed fixed-order gain is $0.90$ for $d>s>o$. The asterisk marks one fixed random permutation; no learned ordering policy is evaluated. These intervals compare each order with MV rather than directly with the other orders. They establish neither a uniquely preferred direction nor equivalence between different orders.

The full-objective and no-explicit-ordering gains are each measured relative to MV. Subtracting their point estimates is not a direct paired significance test. Moreover, no-explicit-ordering retains the category-specific retention bounds and their implied preference, so it does not remove the entire prior.

  \begin{table*}[!tp]\centering
  \caption{Follow-up CIFAR-100 fixed-order and original-objective results under the adjusted protocol. Accuracy is in percent; $\Delta$ compares exposed S5 with MV in percentage points. Intervals are reported 95\% intervals. The asterisk marks a single fixed random permutation, not a learned policy. These follow-up endpoints are distinct from the primary three-operator endpoint. Each interval compares with MV, not with another order.}\label{tab:origXII}
  \begingroup\footnotesize\setlength{\tabcolsep}{4pt}\renewcommand{\arraystretch}{1.12}%
  \begin{adjustbox}{max width=\textwidth}\begin{tabular}{@{}lcccc@{}}
\toprule
Method / order & Clean & Exposed S5 & Held-out S5 & $\Delta$ exposed [95\% CI] \\
\midrule
\multicolumn{5}{l}{\emph{Fixed orders}} \\
Matched MV & $85.00$ & $56.00$ & $49.50$ & --- \\
$s>d>o$ & $85.25$ & $56.80$ & $49.75$ & $+0.80 [0.22, 1.38]$ \\
$o>d>s$ & $85.20$ & $56.60$ & $49.67$ & $+0.60 [0.24, 0.96]$ \\
$s>o>d^*$ & $85.05$ & $56.10$ & $49.46$ & $+0.10 [-0.47, 0.67]$ \\
$d>s>o$ & $85.28$ & $56.90$ & $49.90$ & $+0.90 [0.56, 1.24]$ \\
$d>o>s$ & $85.10$ & $56.30$ & $49.55$ & $+0.30 [-0.06, 0.66]$ \\
$o>s>d$ & $85.00$ & $56.00$ & $49.50$ & $0.00 [-0.44, 0.44]$ \\
\midrule
\multicolumn{5}{l}{\emph{Original objective}} \\
Full CESE-A & $85.50$ & $57.00$ & $49.90$ & $+1.00 [0.75, 1.25]$ \\
No explicit ordering & $85.30$ & $56.70$ & $49.70$ & $+0.70 [0.50, 0.90]$ \\
\bottomrule
\end{tabular}
\end{adjustbox}%
  \endgroup\end{table*}

\subsection{Dataset and Held-Out Recognition Results}

Full CESE-A improves exposed S5 by $1.00$ point on CIFAR-100, but its $0.40$-point held-out gain has an interval containing zero (Table~\ref{tab:origXXII}). Tiny-ImageNet's exposed and held-out intervals also contain zero. Across the two datasets and the two designated held-out operators, every reported S1--S5 mean interval contains zero (Table~\ref{tab:origXXIII}). These results do not establish a consistent positive effect on those endpoints, equivalence, or significant deterioration.

The severity-resolved classification tests are distinct from LOCO in Section~\ref{sec:offlineProbes}. LOCO omits a corruption only from probe fitting and leaves the recognition model unchanged. The follow-up classifier records designate contrast and Gaussian noise as held-out operators, with the execution-documentation limits stated above. The seed-level observations in Table~\ref{tab:origXXIV} support the full CIFAR-100 A comparison and do not supply seed-level outcomes for every variant.

  \begin{table*}[!tp]\centering
  \caption{Follow-up formulation-A results across datasets under the adjusted protocol. Accuracy is in percent; differences are percentage points. Both interval columns compare the displayed method with its dataset-specific matched MV baseline. These results are separate from the earlier dataset comparison protocol and from the primary paired comparison.}\label{tab:origXXII}
  \begingroup\footnotesize\setlength{\tabcolsep}{4pt}\renewcommand{\arraystretch}{1.12}%
  \begin{adjustbox}{max width=\textwidth}\begin{tabular}{@{}llccccc@{}}
\toprule
Dataset & Method & Clean & Exposed S5 & Held-out S5 & $\Delta$ exposed [95\% CI] & $\Delta$ held-out [95\% CI] \\
\midrule
CIFAR-100 & Matched MV & $85.00$ & $56.00$ & $49.50$ & --- & --- \\
CIFAR-100 & Full CESE-A & $85.50$ & $57.00$ & $49.90$ & $+1.00 [0.75, 1.25]$ & $+0.40 [-0.51, 1.31]$ \\
CIFAR-100 & CESE-A w/o explicit ordering & $85.30$ & $56.70$ & $49.70$ & $+0.70 [0.50, 0.90]$ & $+0.20 [-0.54, 0.94]$ \\
Tiny-ImageNet & Matched MV & $66.00$ & $35.00$ & $29.00$ & --- & --- \\
Tiny-ImageNet & Full CESE-A & $66.00$ & $34.70$ & $28.95$ & $-0.30 [-1.03, 0.43]$ & $-0.05 [-0.72, 0.62]$ \\
Tiny-ImageNet & CESE-A w/o explicit ordering & $66.00$ & $35.00$ & $29.00$ & $0.00 [-0.42, 0.42]$ & $0.00 [-0.45, 0.45]$ \\
\bottomrule
\end{tabular}
\end{adjustbox}%
  \endgroup\end{table*}

  \begin{table*}[!tp]\centering
  \caption{Follow-up classification accuracy on contrast and Gaussian noise, designated as held-out operators in the additional experiment. CIFAR and Tiny denote CIFAR-100 and Tiny-ImageNet. The mean gives equal weight to S1--S5; its reported interval compares CESE-A with MV for the same dataset and operator. Accuracy is in percent and differences are percentage points. This is a classifier test, distinct from LOCO probe fitting.}\label{tab:origXXIII}
  \begingroup\footnotesize\setlength{\tabcolsep}{4pt}\renewcommand{\arraystretch}{1.12}%
  \begin{adjustbox}{max width=\textwidth}\begin{tabular}{@{}lllccccccc@{}}
\toprule
Dataset & Method & Operator & S1 & S2 & S3 & S4 & S5 & Mean & $\Delta$ mean [95\% CI] \\
\midrule
CIFAR & MV & Contrast & $80.00$ & $73.50$ & $66.50$ & $59.80$ & $54.00$ & $66.76$ & --- \\
CIFAR & CESE-A & Contrast & $80.21$ & $73.80$ & $66.89$ & $60.28$ & $54.60$ & $67.16$ & $+0.40 [-0.17, 0.96]$ \\
CIFAR & MV & Gaussian noise & $78.00$ & $69.50$ & $60.40$ & $52.20$ & $45.00$ & $61.02$ & --- \\
CIFAR & CESE-A & Gaussian noise & $78.07$ & $69.60$ & $60.53$ & $52.36$ & $45.20$ & $61.15$ & $+0.13 [-0.51, 0.78]$ \\
Tiny & MV & Contrast & $59.00$ & $53.50$ & $47.00$ & $40.50$ & $34.00$ & $46.80$ & --- \\
Tiny & CESE-A & Contrast & $58.96$ & $53.45$ & $46.94$ & $40.42$ & $33.90$ & $46.73$ & $-0.07 [-0.46, 0.33]$ \\
Tiny & MV & Gaussian noise & $56.00$ & $47.50$ & $39.50$ & $31.50$ & $24.00$ & $39.70$ & --- \\
Tiny & CESE-A & Gaussian noise & $56.00$ & $47.50$ & $39.50$ & $31.50$ & $24.00$ & $39.70$ & $0.00 [-0.52, 0.52]$ \\
\bottomrule
\end{tabular}
\end{adjustbox}%
  \endgroup\end{table*}

  \begin{table*}[!tp]\centering
  \caption{Five seed-level follow-up results for CIFAR-100, Matched MV and full CESE-A. Accuracy and the displayed S5 difference are in percent and percentage points, respectively. The final row is the arithmetic mean. These observations reproduce the exposed and held-out S5 intervals in Table~\ref{tab:origXXII}; they do not provide seed-level records for the other variants.}\label{tab:origXXIV}
  \begingroup\footnotesize\setlength{\tabcolsep}{4pt}\renewcommand{\arraystretch}{1.12}%
  \begin{adjustbox}{max width=\textwidth}\begin{tabular}{@{}lccccccc@{}}
\toprule
Seed & MV clean & CESE-A clean & MV exposed S5 & CESE-A exposed S5 & $\Delta$ S5 & MV held-out S5 & CESE-A held-out S5 \\
\midrule
$0$ & $84.72$ & $85.07$ & $55.45$ & $56.15$ & $+0.70$ & $48.80$ & $48.30$ \\
$1$ & $85.08$ & $85.68$ & $56.20$ & $57.40$ & $+1.20$ & $50.00$ & $51.25$ \\
$2$ & $85.31$ & $85.73$ & $56.60$ & $57.50$ & $+0.90$ & $50.30$ & $50.50$ \\
$3$ & $84.86$ & $85.41$ & $55.65$ & $56.75$ & $+1.10$ & $49.00$ & $50.05$ \\
$4$ & $85.03$ & $85.61$ & $56.10$ & $57.20$ & $+1.10$ & $49.40$ & $49.40$ \\
Mean & $85.00$ & $85.50$ & $56.00$ & $57.00$ & $+1.00$ & $49.50$ & $49.90$ \\
\bottomrule
\end{tabular}
\end{adjustbox}%
  \endgroup\end{table*}

\subsection{Threshold and Margin Sensitivity under the Adjusted Protocol}

The default threshold setting has the highest displayed exposed-S5 mean in the tested grid (Table~\ref{tab:origXXV}). Several alternatives reduce that mean, including $\rho_o=0.25$, which falls below MV. The interval $[-0.003,0.802]$ for $\rho_d=0.30$ contains zero at the supplied precision.

Setting $\gamma=0$ removes the positive margin but retains the ordering hinge. Setting the ordering coefficient to zero removes the explicit loss. Their matching displayed point estimates do not make them the same experiment. These observations describe the stated grid under the adjusted protocol; they do not establish an optimum beyond that tested setting.

The separate follow-up A/B record is retained in Table~\ref{tab:origXXVI} with its original pooled-balancing B definition. Neither that table nor the threshold grid provides the aggregation-only comparison specified in Section~\ref{sec:aggregationOnly}.

  \begin{table*}[!tp]\centering
  \caption{Follow-up sensitivity of CESE-A on CIFAR-100. Accuracy is in percent. Both difference columns concern exposed S5, relative to Matched MV and to the default CESE-A setting $(\rho_d,\rho_o,\gamma)=(0.40,0.35,0.05)$, respectively, with reported 95\% intervals. Setting $\gamma=0$ removes the positive margin, not the explicit ordering loss.}\label{tab:origXXV}
  \begingroup\footnotesize\setlength{\tabcolsep}{4pt}\renewcommand{\arraystretch}{1.12}%
  \begin{adjustbox}{max width=\textwidth}\begin{tabular}{@{}lccccccc@{}}
\toprule
$\rho_d$ & $\rho_o$ & $\gamma$ & Clean & Exposed S5 & Held-out S5 & $\Delta$ MV [95\% CI] & $\Delta$ default [95\% CI] \\
\midrule
$0.40$ & $0.35$ & $0.05$ & $85.50$ & $57.00$ & $49.90$ & $+1.00 [0.75, 1.25]$ & --- \\
$0.30$ & $0.35$ & $0.05$ & $85.25$ & $56.40$ & $49.61$ & $+0.40 [-0.003, 0.802]$ & $-0.60 [-0.89, -0.31]$ \\
$0.50$ & $0.35$ & $0.05$ & $85.10$ & $56.00$ & $49.43$ & $0.00 [-0.36, 0.36]$ & $-1.00 [-1.22, -0.78]$ \\
$0.40$ & $0.25$ & $0.05$ & $84.90$ & $55.60$ & $49.15$ & $-0.40 [-0.72, -0.08]$ & $-1.40 [-1.72, -1.08]$ \\
$0.40$ & $0.45$ & $0.05$ & $85.30$ & $56.70$ & $49.75$ & $+0.70 [0.44, 0.96]$ & $-0.30 [-0.63, 0.03]$ \\
$0.40$ & $0.35$ & $0.00$ & $85.30$ & $56.70$ & $49.70$ & $+0.70 [0.34, 1.06]$ & $-0.30 [-0.59, -0.01]$ \\
$0.40$ & $0.35$ & $0.02$ & $85.40$ & $56.80$ & $49.80$ & $+0.80 [0.60, 1.00]$ & $-0.20 [-0.45, 0.05]$ \\
$0.40$ & $0.35$ & $0.10$ & $85.00$ & $55.70$ & $49.25$ & $-0.30 [-0.95, 0.35]$ & $-1.30 [-1.78, -0.82]$ \\
\bottomrule
\end{tabular}
\end{adjustbox}%
  \endgroup\end{table*}

\balance
\section{Diagnostic Visuals and Reference-Constraint Illustration}
\label{sec:visuals}

\begin{figure*}[!tbp]
 \centering
 \includegraphics[width=0.98\textwidth]{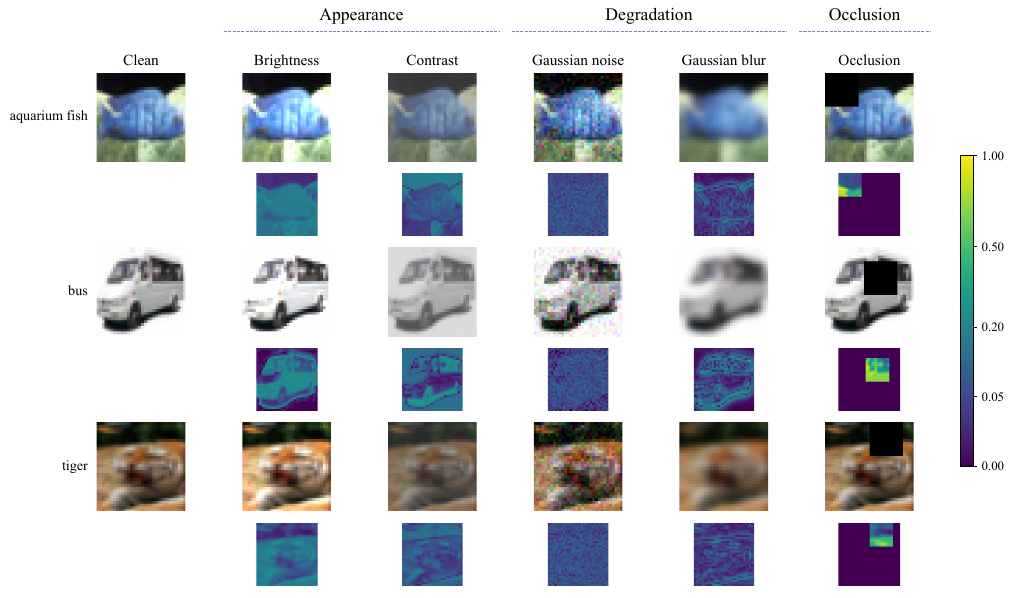}
 \caption{Diagnostic perturbations on CIFAR-100 test images [15]. Columns show clean images, brightness scaled by $1.35$, contrast scaled by $0.55$ about the image-wide RGB mean, Gaussian noise with SD $0.08$ on $[0,1]$ followed by clipping, Gaussian blur with $\sigma=1.2$ pixels, and a randomly placed black $12\times12$ square. Native resolution is $32\times32$; the three examples use seed 20261001. Heatmaps show channel-averaged absolute changes from clean RGB on a shared $[0,1]$ square-root scale. These settings differ from experimental severities. The maps show pixel changes, not routing responses.}
 \label{fig:original2}
\end{figure*}

\begin{figure*}[!tp]
 \centering
 \includegraphics[width=0.90\textwidth]{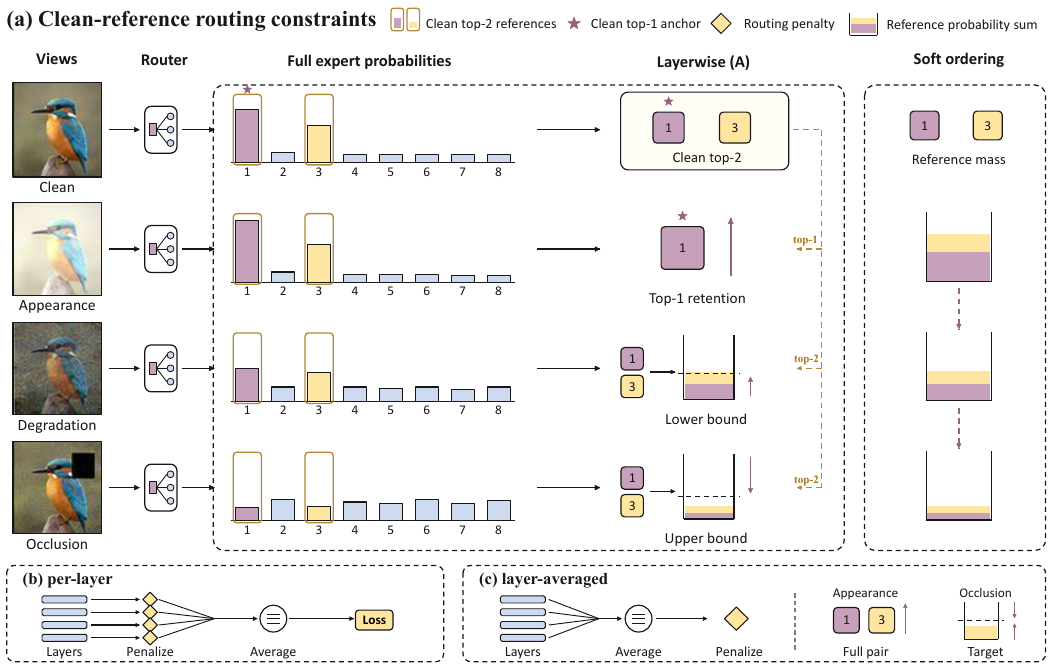}
 \caption{Schematic conditional-routing constraints for A and historical B. (a) The clean view defines a top-2 reference set and a top-1 anchor. A encourages appearance affinity to the anchor, penalizes degradation mass below a lower bound and occlusion mass above an upper bound, and applies soft ordering to full reference-set masses. (b) A applies penalties before averaging layers. (c) Historical B averages reference masses first, retains appearance mass on the full set, and uses a two-sided occlusion target. It therefore differs from A in multiple components. All masses use the full router softmax. Threshold arrows indicate correction directions; expert identities, probability bars, and liquid levels are schematic. This illustration does not constitute an aggregation-only experiment or a result for corrected B.}
 \label{fig:original3}
\vspace{8pt}
 \includegraphics[width=0.90\textwidth]{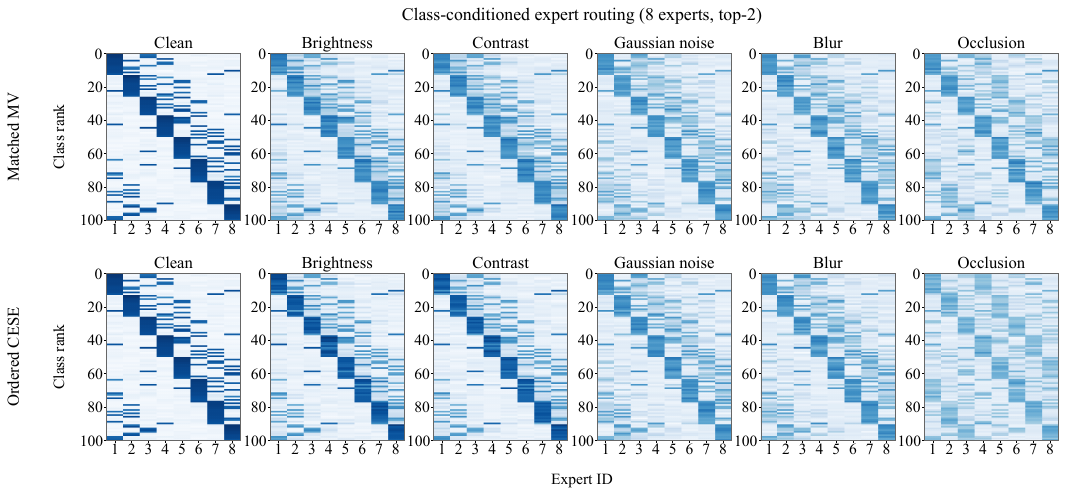}
 \caption{Qualitative expert-selection frequencies by class rank and expert ID. Rows are Matched MV and Ordered CESE; columns are clean, brightness, contrast, Gaussian noise, blur, and occlusion. Darker blue indicates higher frequency. A numerical color scale, the layer, seed aggregation, class ordering, denominator, and expert alignment are not documented. This figure therefore does not support quantitative cross-model or cross-seed comparisons and does not establish per-layer utilization balance.}
 \label{fig:original5}
\end{figure*}

Figure~\ref{fig:original2} shows image-space diagnostic transformations, not model routing measurements. Figure~\ref{fig:original3} retains the schematic comparison of A and the original B conditional losses. Its B panel illustrates the original retention and aggregation choices; it does not depict an evaluated balancing correction. Figure~\ref{fig:original5} retains qualitative expert-selection patterns with the original reporting limits. Quantitative routing conclusions rely on the numerical tables with specified protocols.

\end{document}